\pdfoutput=1
\documentclass[conference]{IEEEtran}
\usepackage{cite}
\usepackage{graphicx}
\usepackage{url}
\usepackage[table]{xcolor}
\usepackage{booktabs,capt-of,placeins}
\usepackage[hidelinks]{hyperref}
\definecolor{winner}{HTML}{D2EAE5}

\IEEEoverridecommandlockouts
\begin{document}
\title{Multi-agent Quadruped Cooperation: How Contact Choice and Team Size Affect Delivery}
\author{\IEEEauthorblockN{Shrish Choudhary}
\IEEEauthorblockA{\textit{MIT EECS} \\
Cambridge, USA \\
shrishc@mit.edu}
}
\IEEEaftertitletext{\noindent
\begin{minipage}[c]{.48\textwidth}\small
\textbf{\textit{Abstract---}When a single robot struggles to push an object, an additional robot can help complete the task. While an additional robot can help, the way it is trained and the size of the team heavily influence the task performance. We explore this coordination through a quadruped manipulation task using ANYmal in simulation across twelve object shapes with position and heading targets. We test multi-agent learning methods and planning to evaluate the benefit of various coordination attempts. 
We find that at 20\,kg, one quadruped delivered 89\% of objects and a jointly trained pair delivered 90\%, while when we increased to 60\,kg, the pair delivered 53\% versus 25\% alone. We also found that object shapes greatly affect manipulation tasks, where assigning contacts explicitly raised success on a 60\,kg arch from 17.5\% with traditional MAPPO methods to 72.5\%. Our multi-robot contact planner setup found its best completion percentage after extending the deadline from 80 to 140 seconds, which raised delivery from 62.3\% to 71.8\% for the original planner and from 62.4\% to 74.8\% when the planner penalized repeated failed contacts. We then tested recruitment by completing tasks with and without a helper. Across our evaluations, we found that recruiting a third robot increased delivery by 8.8 percentage points, while recruiting a fourth reduced it by 7.2 points. After the fourth robot joined, the first three supplied 20\,N less force toward the goal, and the newcomer contributed only 12\,N.}

\par\vspace{0.4em}
\noindent\textbf{Code:}
\href{https://github.com/ShrishChou/QuadCoop}
{\nolinkurl{github.com/ShrishChou/QuadCoop}}

\end{minipage}\hfill
\begin{minipage}[c]{.47\textwidth}\centering
\includegraphics[width=.92\linewidth]{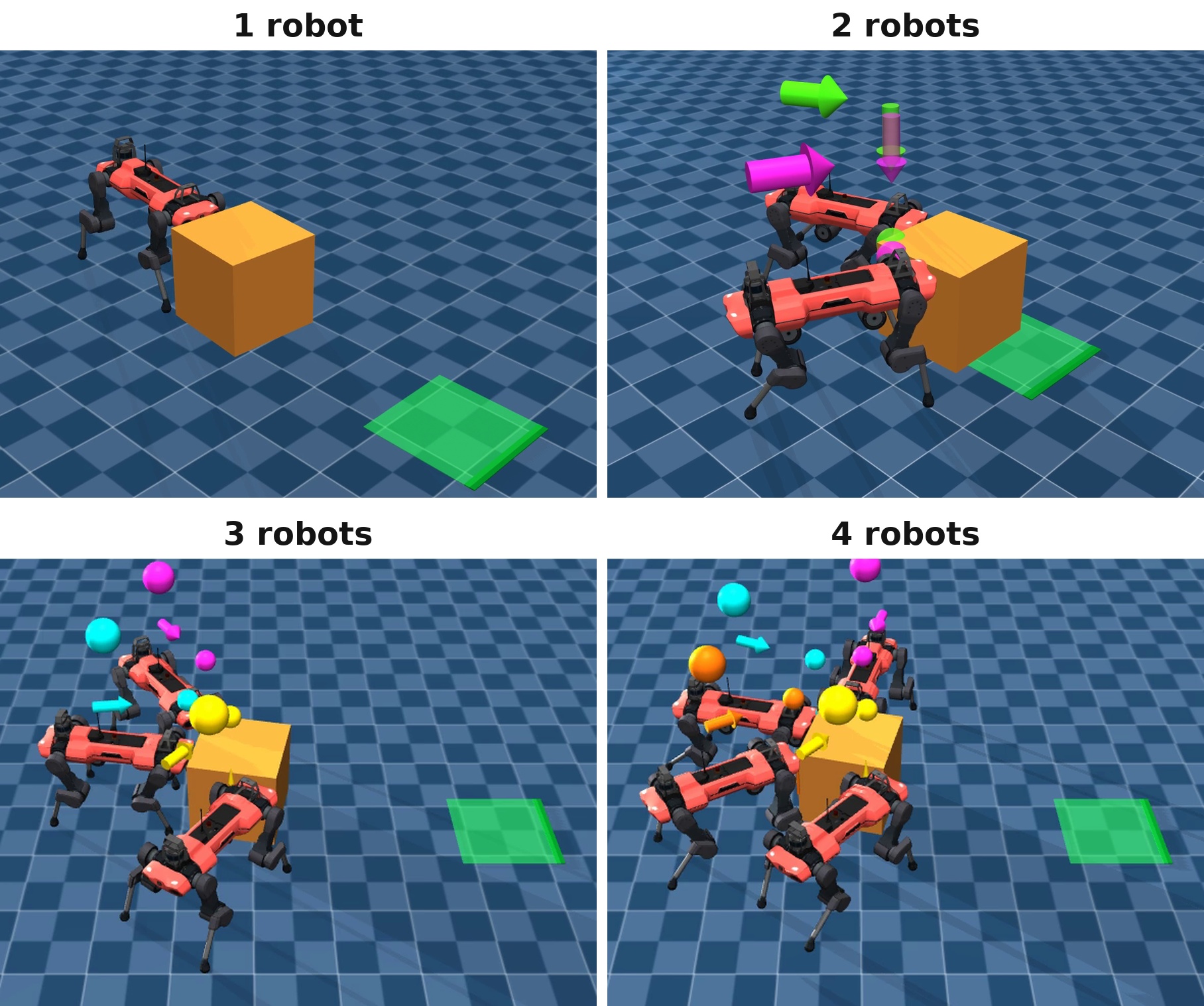}
\captionof{figure}{Different groups of ANYmals pushing an 80\,kg cube toward the green target. The solo pusher failed, the duo and trio succeeded, and the four-robot team timed out.}\label{fig:hero}
\end{minipage}\vspace{1em}}
\maketitle
\pagestyle{plain}\thispagestyle{plain}

\section{Introduction}

Coordination comes in many forms and can greatly help or hinder progress if not learned properly. We choose the task of pushing an object to a goal position with a goal orientation, which tests not only translation, but additionally the ability for robots to accurately control orientation. This problem increases in complexity as more agents are added and requires multiple levels of coordination that are challenging. We study how much joint training improves cooperative pushing, which objects benefit from assigning contacts explicitly, and when a team gains from recruiting one more robot.

We evaluate these choices in QuadCoop, where simulated ANYmal quadrupeds are tasked to bring an object within 10\,cm and $6^\circ$ of its target pose and hold it there for one second. Our main benchmark comprises 1,920 trials per system, which come from combinations of twelve shapes, four masses, ten starting positions, and four goal configurations. A single pusher uses maps of the object to command a learned walker. We compare it with pairs trained using independent or multi-agent proximal policy optimization (IPPO and MAPPO). We continue our comparison by introducing a contact planner system for scalability and aiming to create the expected behavior RL was not finding. Through this we were able to also evaluate different choices of the number of robots and the use of regret minimization to determine participation. We focused our evaluations on 12 distinctly shaped objects with different profiles. Through trying various approaches to a complex task, we evaluate the benefits and drawbacks of multiple different methods and suggest possible continuations of this exploration to be continued in the future.

\section{Related Work}

\subsection{Learning to push with legged robots}
Pushing objects is generally a friction challenge. We push an object by using the friction between our feet and the ground to apply a force forward. In the case of a quadruped, this requires a stable contact between certain legs and a way to contact and manipulate the object. Previous work done with FALCON establishes an approach using a humanoid embodiment by training a lower-body locomotion policy that works under heavy loads while keeping upper-body controls~\cite{falcon}. In an example, a humanoid's hands are pulled while requiring a certain direction and velocity of walking. We use this idea to use force fields and objects in the training of the underlying walkers for robust movement and control that higher abstractions can rely on. At the team level, Eoh and Park use curriculum learning for cooperative object transportation~\cite{eoh}, and Yu et al. establish PPO as a competitive baseline across cooperative multi-agent games~\cite{yu}. The closest quadrupedal pushing system is MAPush. Feng et al. use Unitree Go1 quadrupeds and approach the task by using a planner focused on breaking down the path of the object to the goal by selecting intermediate goals in the trajectory~\cite{mapush}. MAPush, however, does not focus on a wide variety of objects and is restricted to 3 shapes: a cuboid, a cylinder, and a T shape. We look to evaluate harder objects where pushing the center of mass or simpler algorithms will struggle.

\subsection{Contact planning and team size}
For harder objects we expect RL may not be able to learn the intended actions. For this we use Lynch and Mason who characterize how contact location and push direction constrain planar object motion~\cite{lynch}. Lindzey et al. ask how many mobile robots suffice to move an object through an environment when robots must be able to reach suitable pushing positions~\cite{lindzey}. Tang et al. bring these choices together by searching over contact configurations and pushing forces, then using feedback control to track the resulting motion~\cite{tang}. Xie et al. instead use a learned policy to choose a surface contact and a model predictive controller to execute the maneuver~\cite{xie}. Our planner instead searches a finite set of predefined contacts which we created for each object as we show in Figure~\ref{fig:archpair}. We assume for a new object we can generate such contact profiles with the use of a simple rule-based approach or an LLM. We then use feedback and exploration to evaluate different pairs that can use locomotion to realize the best approaches. A high-scoring contact may struggle when some information is not available or if there is drift from the expectation of the underlying walker and the actual action. Having a system that penalizes stalling and repeated failures enables the robot to find solutions in adversarial cases and account for drift that may exist in the simulation-to-real gap or between its planner and walker policies.

\subsection{Learning when and how a helper should join}
With heavier objects, we humans often will ask for help from another person. We explore this same idea by exploring how policies can use information to decide whether to request help from an additional helper and how to integrate the helper. We look into two main methods by simulating different options and learning with partial and full information. We connect our dispatch experiments to prediction with expert advice~\cite{hedge} and to bandit methods such as EXP3 and EXP4, which update from the payoff of the selected action~\cite{auer}. We look to answer if recruitment is strictly weight-based and if it always holds to add an additional helper for harder tasks. Simply accepting a helper also raises the question of the best way to integrate a helper as an extraneous agent or as a learned part of the team.

As team size increases, we see that the actual approach to the object becomes a harder problem. Two robots may go to different contacts but run into each other. Meng et al. learn to generate schedules that resolve conflicts among robots moving through shared space~\cite{meng}. Zheng et al. learn which robots should receive priority in a warehouse path planner~\cite{zheng}. Priority serves as an interesting problem, especially in coordination. We see the idea of a leader-follower relationship which current planners seem to use. Priority establishes an implicit hierarchy that each agent is blind to, but prior work is yet to establish how priority shifts when team sizes shift and if teammates are introduced as movement is occurring. We explore the question of the importance of priority and how we can evolve a high-level planner to make use of other choices in walkers and pushers to complete tasks with differing levels of difficulty and information.

\section{System and Task}
\label{sec:task}
For our task we work with ANYmal-C quadrupeds in MuJoCo. We use a flat plane and place the robot in a start position with a set goal position and orientation on the XY plane. For success we require a delivery to remain within 10\,cm and $6^\circ$ of its target for one continuous second within an 80\,s episode. We set the outcome in 3 areas: 1. \textbf{success}, where the team moves the object into its success criteria; 2. \textbf{timeout}, where the team has not fallen but does not reach the goal; and 3. \textbf{fall}, where one or more of the robots in the team tip over 90 degrees. A timeout could very well result in a success if it is given more time, as we found when we extended the time limit to 140 seconds, which we go into in the Discussion section C. Our decision on the success criteria ensures the robots cannot simply force the objects through, especially in rolling cases, and has a small tolerance for error. The hold matters because an object can cross the goal while still rolling or turning. We use the same robot body and walking controller throughout the comparison.

\subsection{Four deliveries for each object}
\begin{figure}[!ht]\centering
\includegraphics[width=1\columnwidth]{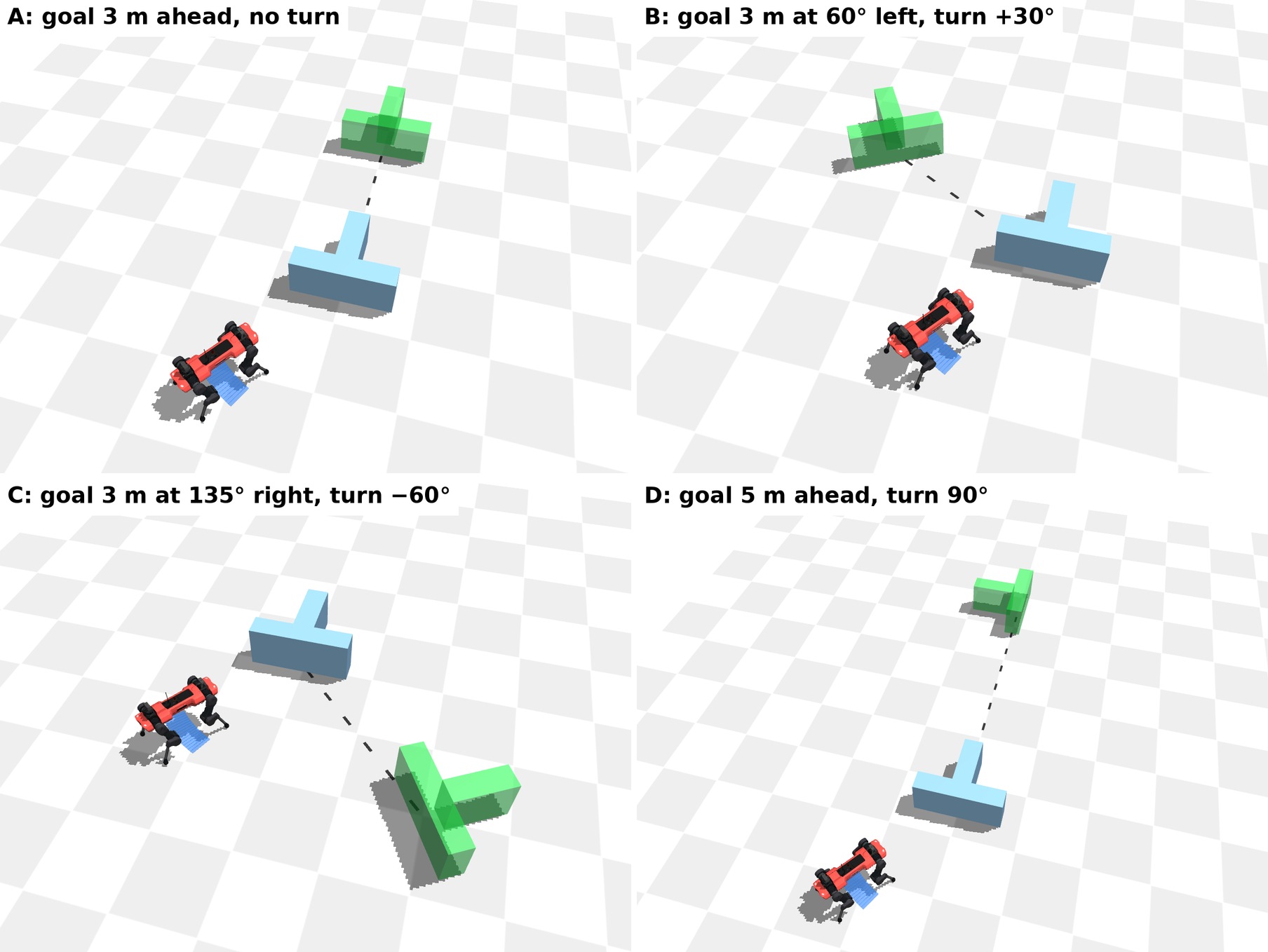}
\caption{Using the example of the T object we show four different end points. The blue object shows the initial robot placement range while the green object shows the target pose. A goes 3\,m forward, B goes left, C goes behind and right, and D goes 5\,m forward with a turn.}\label{fig:starts}\end{figure}

Figure~\ref{fig:starts} shows the four different goal configurations where A focuses on simple translation, B focuses on translation with rotation, C introduces backward movement, and D requires the longest transport and the largest nominal turn. We vary the robot's initial bearing and gap between repeats. An important consideration is that we allow symmetric objects to have either correct orientation as long as it meets the profile while the sphere has no heading requirement.

\subsection{Objects and loads}
\begin{figure}[!ht]\centering
\includegraphics[width=1\columnwidth]{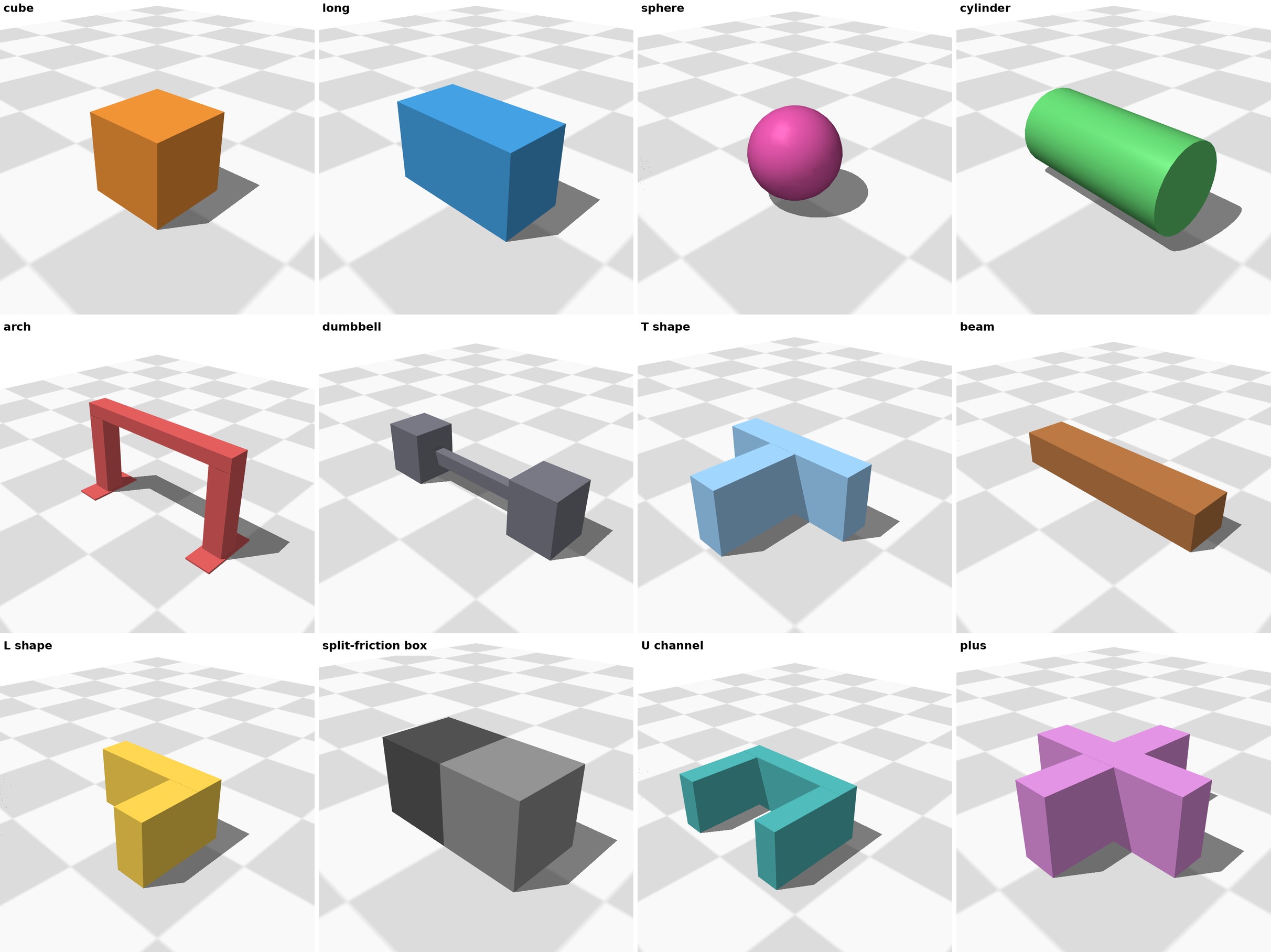}
\caption{Renderings of the twelve objects used in evaluation. Floor squares are 0.5\,m. The narrow beam, L shape, U channel, plus shape, and split-friction block only show up in evaluation and not training. We later removed the beam and split-friction block since the push position was not able to properly manipulate low objects and there was insufficient information for split-friction objects.}\label{fig:objects}\end{figure}

The solo pusher trains on seven objects: cube, long rectangular block, sphere, horizontal cylinder, arch, dumbbell, and T shape. Figure~\ref{fig:objects} shows why shape matters to a robot pushing with its body. For example, the center of the arch is empty at contact height, making a general center of the object push wrong. A sphere can roll in any horizontal direction while a horizontal cylinder rolls most readily across its axis, making rolling contacts a hard task. A narrow beam offers leverage far from its center, but also rotates when pushed off center, requiring different leanings. We use the beam, L shape, U channel, plus shape, and split-friction block for keeping diversity of contact points as well as interesting profiles for the robots to learn. These objects were chosen with multi-agent coordination in mind to test expected edge cases and to extend to harder coordination objects~\cite{mapush}.

We test every object at 20, 40, 60, and 80\,kg. We hypothesize that single-pusher policies will work well on lower masses but heavier masses will require cooperation and have better performance with the team.  For each mass we use ten separate robot placements for each of the four deliveries and twelve objects to test different approaches and movements. This gives 40 trials per object and mass, 480 per mass, and 1,920 per controller. Of the 3 criteria, timeouts and falls make up the failure cases and success makes up the completed case.

\section{Walking Under Load}
To decrease the amount of information the policy has to learn, we provide an abstraction that takes an input as a velocity and outputs the joint positions the robot needs to move to. This lower-level walker observes velocity, turn, and lateral moving commands along with body velocities, joint positions and velocities, and its previous joint action.  We froze the walkers for the training of the policies that built on them (solo object pusher, MAPPO, IPPO, contact planner). 

We trained the walker with proximal policy optimization (PPO). We trained this by first training a walker policy with rewards on gait and how closely it followed commanded velocity and direction. We kept 25\% of episodes training on the walker so the walker kept its ability to perform normally rather than the jitter we found when only testing on pushing objects. In the remaining episodes, we introduced different objects (cylinder, cube, sphere, long bar) so that the robot could learn to push various objects and keep a reliable posture for its end use case with planners. We then took motivation from work in~\cite{falcon} and introduced force fields to resist a force rather than an object profile or simple walk. Together, these enabled us to make the policy learn basic walking, resist different forces, and physically push objects. In each test, 64 simulated robots ran for 10\,s. Under a forward command of 0.5\,m/s, ANYmal averaged 0.54\,m/s on clear ground and 0.25\,m/s under a backward force of one quarter of its body weight, with no falls in either condition. The important finding is that pushing is not only a multi-agent issue but also an underlying push problem that needed solving first.

\begin{figure}[!ht]\centering
\includegraphics[width=1\columnwidth]{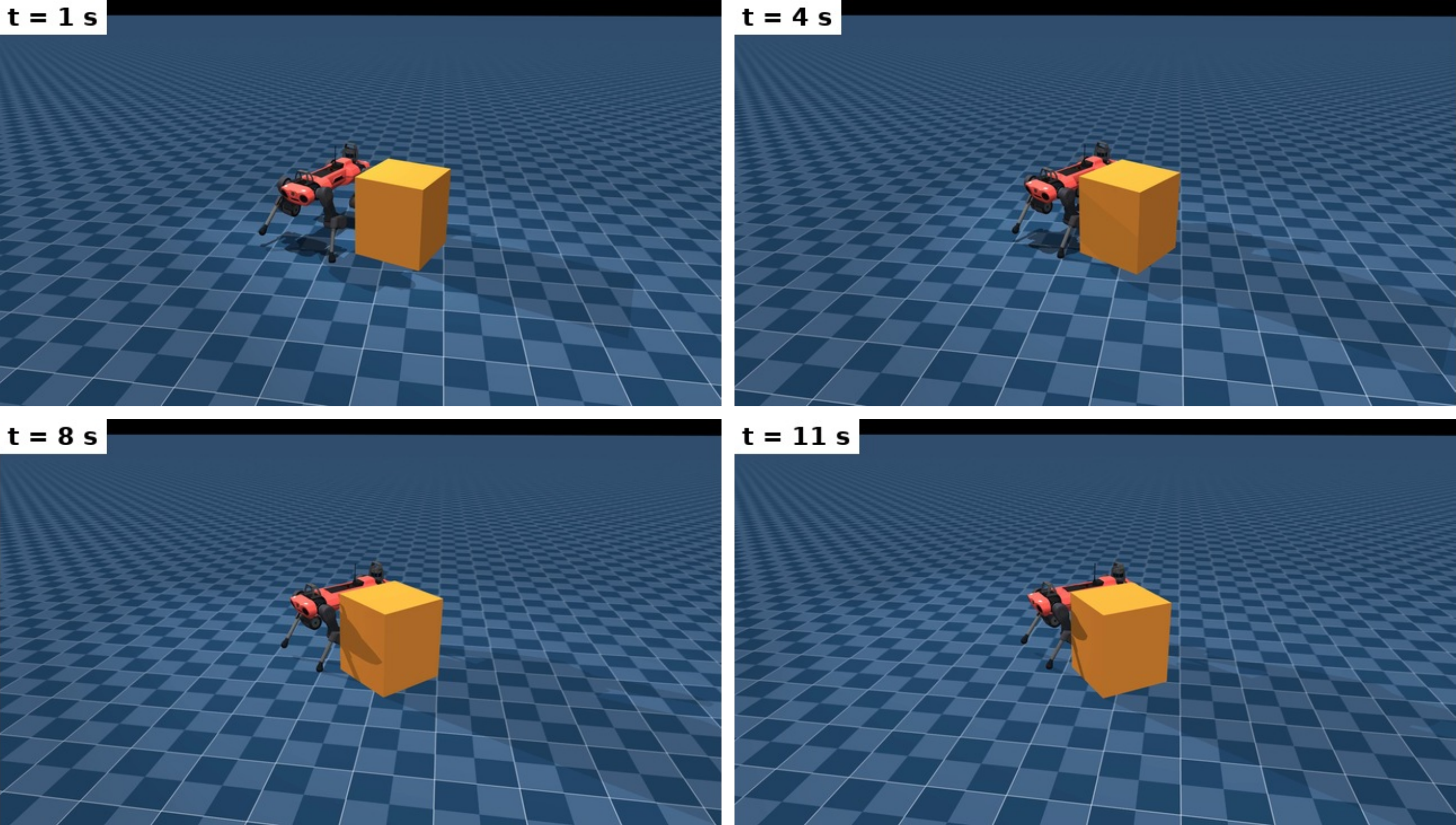}
\caption{ANYmal following a forward velocity command into a 30\,kg cube. This isolates the walker before introducing a policy that chooses where to push.}\label{fig:walker}\end{figure}

Figure~\ref{fig:walker} shows the contact test with a heavier cube.

\section{Single-Robot Pushing}
\subsection{Representing a contact surface}
The solo policy observes its own body motion and tilt, the object's relative position, heading and motion, the direction and heading error to the goal, and the command history. It also receives a compact object description, including its footprint, center of mass, symmetry, ability to roll, and how long it has held the goal. During training, the critic gets privileged information like mass and friction. The actor issues body velocity commands from its own observations which use the underlying frozen walkers from Section~IV.

\begin{figure}[!ht]\centering
\includegraphics[width=1\columnwidth]{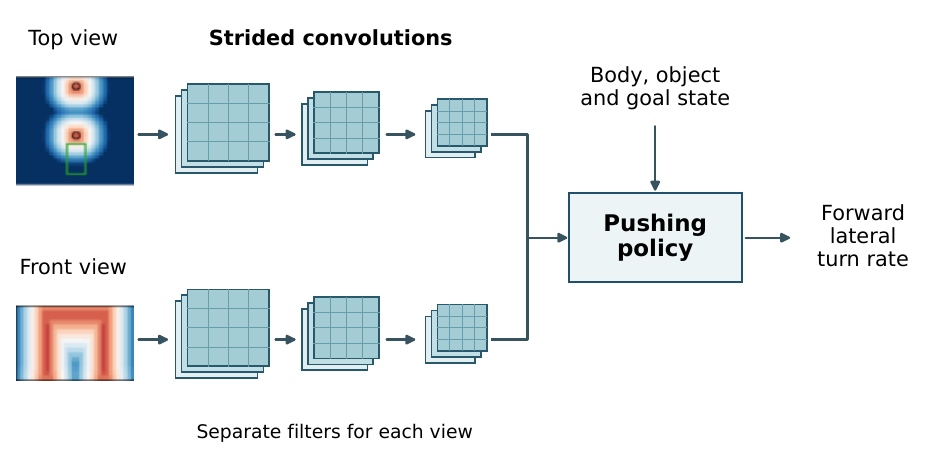}
\caption{Two views of the arch fed to the solo pusher. The colored panels are crops of the simulator map exports. Stacks represent convolution layers at decreasing spatial resolutions. The network combines their output with scalar observations and commands the frozen walker.}\label{fig:cnn}\end{figure}

These scalar inputs describe the overall object but can miss the distinction between a place to push and empty space. We saw this especially in the case of the arch, which is hard to capture in a single word or description. For this we added a robot-centered map of the surfaces at body height and a front profile that shows how the shape changes with height just like LiDAR. We evaluated the map-equipped policy on the same twelve objects across three masses (10, 25, and 40\,kg) with various directions and movements as well as commanded rotations. The maps and their encoders raised success from 72.7\% to 78.8\% while on only 40\,kg, they raised success from 48.3\% to 55.0\%. A convolution applies a learned filter across the profiles of each object we keep in our library. This allows us to use more concrete information rather than just a simple description we had earlier with a center of mass and corner description. This use of perception allows us to account for unique profiles like our dumbbell and arch. We see an example of this with the arch where the top view shows the gap between the pillars while the front view shows the bar above them (Fig.~\ref{fig:cnn}). Separate encoders combine the two views with body, object and goal state to select a walker command.

We initialized the mapped policy from the scalar-input pusher and trained it with PPO over varying object dimensions and masses. We reward progress towards the target position and heading as well as contacting and manipulating an object. We tried a variety of rewards focusing on an idea of work which establishes if the robot is pushing the object in the correct direction but found that this limited interesting abilities. Specifically, in the arch we see that the robot does not always push on the contact face but instead sometimes uses its back leg to wedge the pillar and use it to manipulate it. We did not find incredibly new findings with RL, which was a major motivator for the integration of the contact planner we see in later sections. Physics runs at 200\,Hz while the policy and walker are at 50\,Hz and the robot-centered map updates at 10\,Hz.

\begin{figure*}[!t]\centering
\begin{minipage}[c]{.49\textwidth}\centering\includegraphics[width=\linewidth,height=.30\textheight,keepaspectratio]{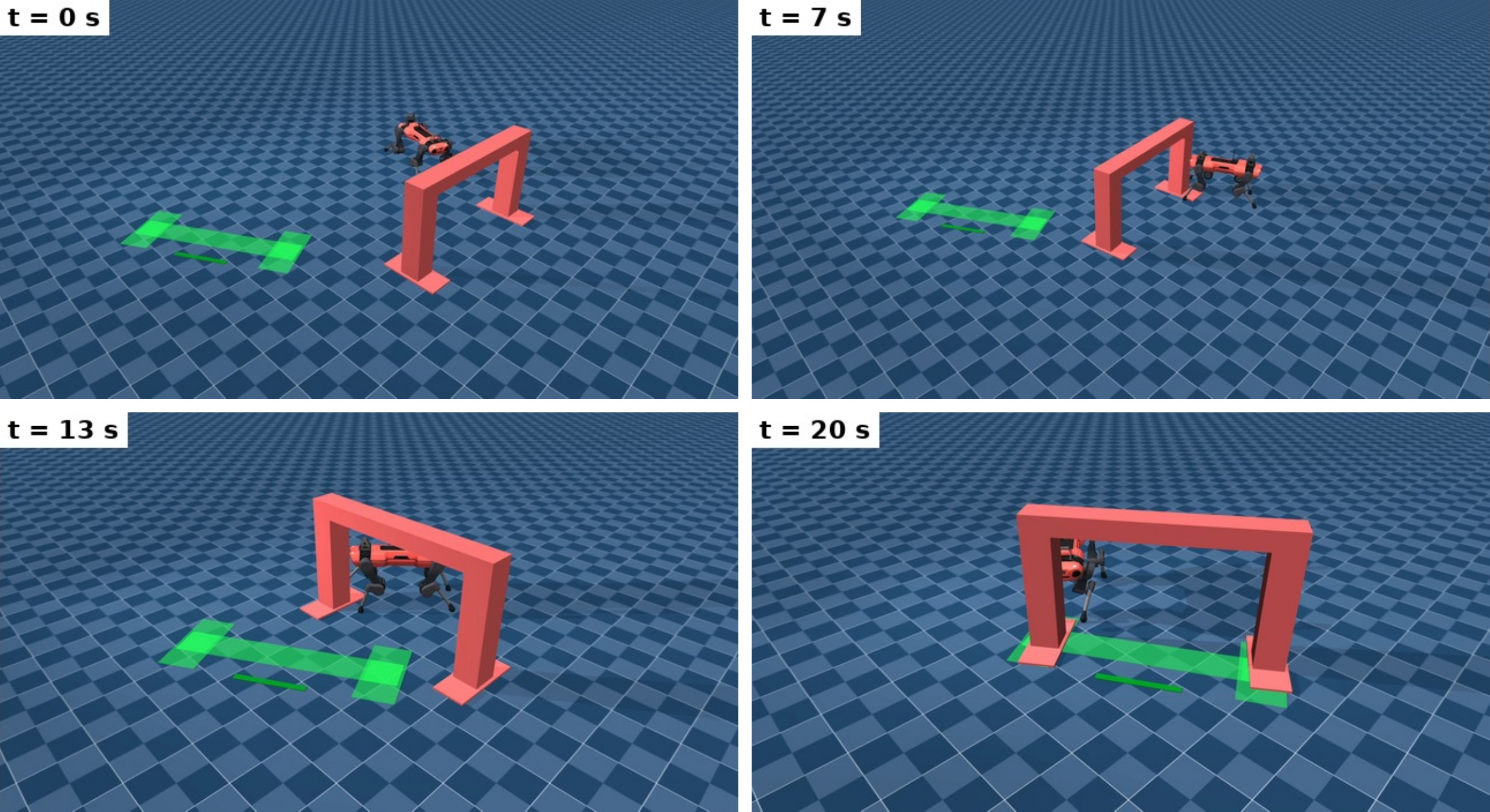}\end{minipage}\hfill
\begin{minipage}[c]{.49\textwidth}\centering\includegraphics[width=\linewidth]{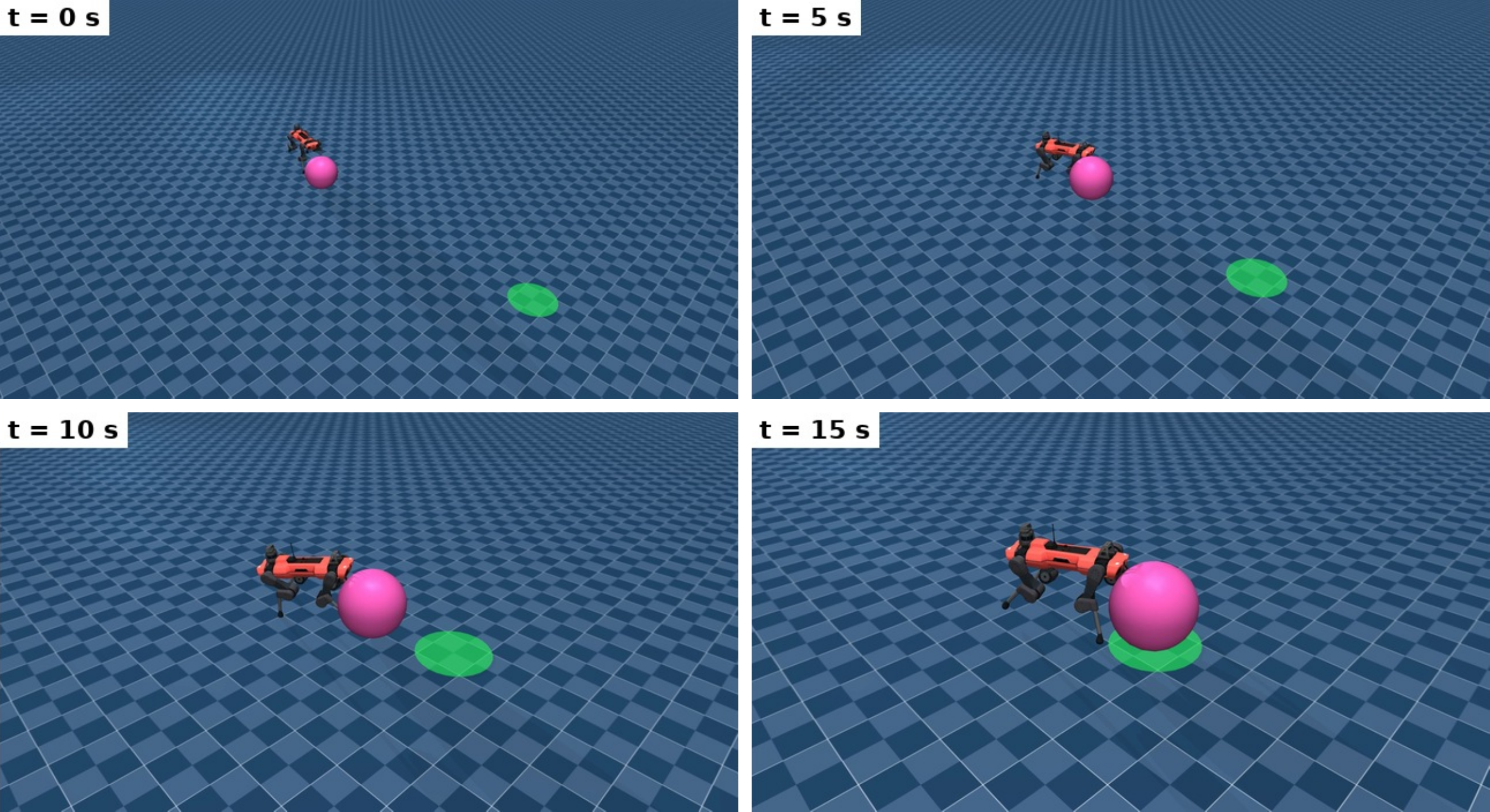}\end{minipage}
\par\smallskip \begin{minipage}{.49\textwidth}\centering\includegraphics[width=\linewidth]{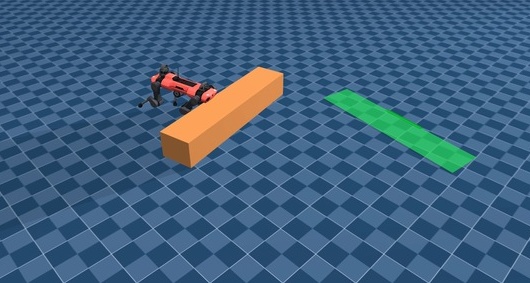}\end{minipage}\hfill\begin{minipage}{.49\textwidth}\centering\includegraphics[width=\linewidth]{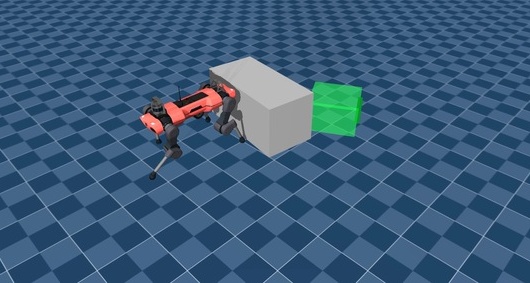}\end{minipage}
\caption{Solo evaluation episodes. Left: a 40\,kg arch with the goal behind and right. Right: an 80\,kg sphere with the distant goal. Rolling allows one robot to deliver the sphere even at the largest mass. Below: solo pushes on the 40\,kg beam and split-friction block.}\label{fig:solofilm}\end{figure*}

\subsection{What one robot can deliver}
Table~\ref{tab:solo} uses the four deliveries in Fig.~\ref{fig:starts}. At 80\,kg, the sphere accounted for 38 of the solo robot's 52 successes. The robot struggled on heavier weights as expected but importantly, turning objects like the cylinder proved challenging with only 25\% success. The performance of our best solo policy motivated the question of whether multiple agents could work together to push harder objects without losing individual work and whether certain shapes require cooperation to be moved.\\
\\
\begin{table}[t]\centering\small
\caption{Single ANYmal delivery success (\%). Each object--mass cell pools four goals and ten placements per goal. The last row pools 480 trials per mass.}
\label{tab:solo}\begin{tabular}{lrrrr}\hline
Object & 20 & 40 & 60 & 80\\\hline
Cube & 100 & 97.5 & 55 & 5\\
Long block & 100 & 90 & 25 & 0\\
Sphere & 100 & 100 & 97.5 & 95\\
Cylinder & 60 & 65 & 37.5 & 25\\
Arch & 57.5 & 37.5 & 17.5 & 2.5\\
Dumbbell & 95 & 47.5 & 10 & 0\\
T shape & 100 & 85 & 20 & 2.5\\
Beam & 80 & 27.5 & 0 & 0\\
L shape & 100 & 82.5 & 25 & 0\\
Split-friction block & 97.5 & 12.5 & 0 & 0\\
U channel & 100 & 80 & 5 & 0\\
Plus & 77.5 & 47.5 & 10 & 0\\
\hline
All objects & 89 & 64.4 & 25.2 & 10.8\\
\hline\end{tabular}\end{table}

Figure~\ref{fig:solofilm} shows examples of the evaluated deliveries.

\section{Learning to Push Together}
\subsection{Adding a robot and training a pair}
For beginning multi-agent training, we started by keeping each robot separate but simply enabling it to see the other. Each ANYmal has its own pushing policy and the same frozen walker. Each actor begins as a copy of the solo actor. In addition to its solo inputs, it sees its teammate's relative position, heading, planar velocity, and most recent walker command. The partner's footprint is also represented on its top-down map when the partner-map input is enabled. The new inputs initially have zero weight, preserving the solo behavior at initialization. Both robots receive reward for moving the object toward the common goal. Each chooses its own action at execution.

We compare two ways of estimating during training how well a push is going~\cite{yu}. We use independent PPO (IPPO) where each robot has its own critic while rewards are given based on the object progress in relation to the goal and observations give the other robots' positions and velocities. With multi-agent PPO (MAPPO), one critic sees both robots' observations and predicts a value for each. For our setup, the IPPO critics inherit the solo robot push critic while the joint MAPPO critic starts fresh since there is no previous joint critic. This required a warm-up for the MAPPO critic that can be seen in the code which needed time to provide meaningful estimates that failed in multiple initial runs. Thus, centralized information changes how the actors learn, while the information available for choosing an action remains local.\\A companion test on ten shapes compares one pusher with two unmodified copies and with the trained pairs. It covers the same four masses and goals, three placements per combination, and two evaluation runs per controller (480 distinct tasks). The beam and split-friction block are excluded from this comparison since the push on the beam required a low push that the walker struggled on. For the split-friction block, our information setup was not sufficient to distinguish the split-friction block from a normal block. The single robot delivered 52.4\%, two solo copies delivered 46.1\%, and the jointly trained IPPO and MAPPO pairs delivered 65.1\% and 65.0\%. At least one robot fell in 37.3\% of two-copy episodes, compared with 11.7\% for IPPO and 13.5\% for MAPPO. Deploying a second copy of a single push policy decreased completion while a jointly trained policy improved delivery and decreased falls.

\begin{figure*}[!t]\centering
\begin{minipage}[c]{.49\textwidth}\centering\includegraphics[width=\linewidth,height=.30\textheight,keepaspectratio]{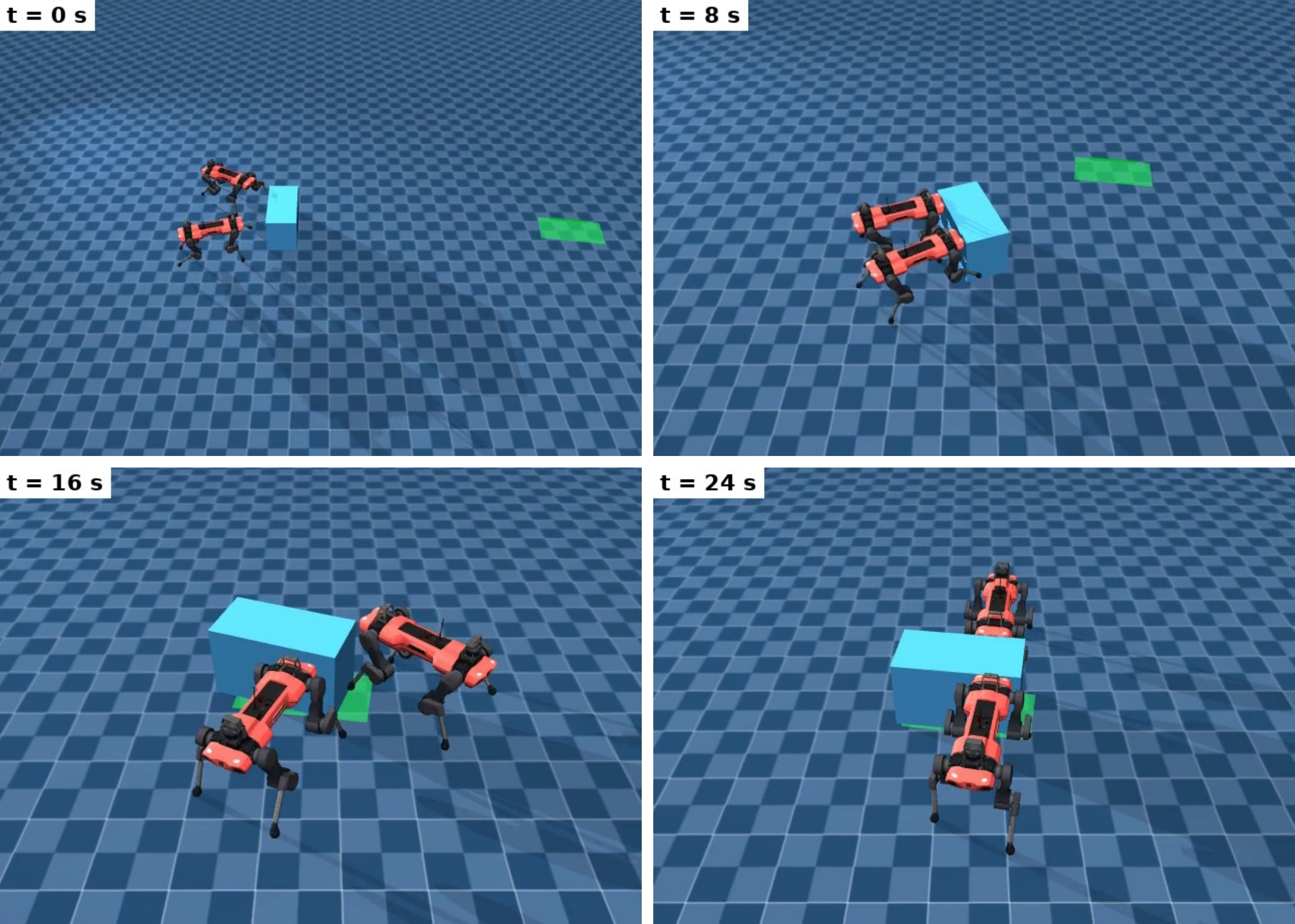}\end{minipage}\hfill
\begin{minipage}[c]{.49\textwidth}\centering\includegraphics[width=\linewidth]{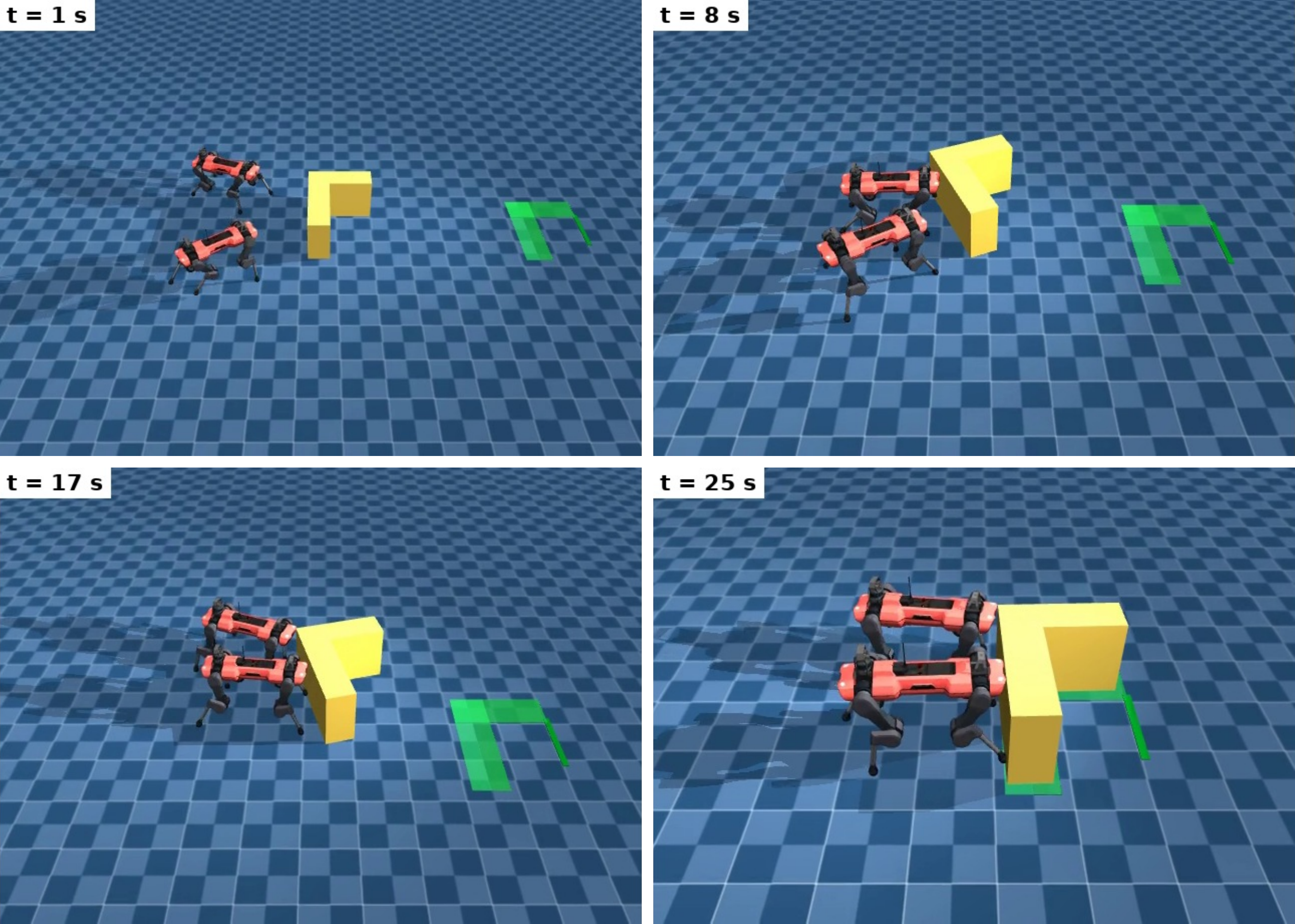}\end{minipage}
\par\smallskip \begin{minipage}{.49\textwidth}\centering\includegraphics[width=\linewidth]{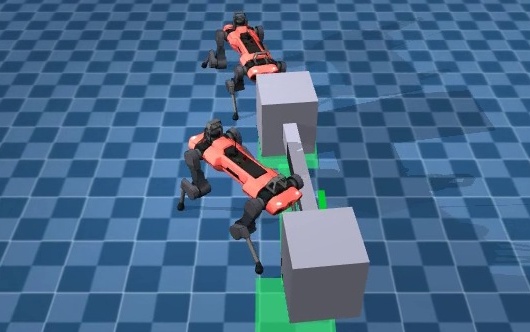}\end{minipage}\hfill\begin{minipage}{.49\textwidth}\centering\includegraphics[width=\linewidth]{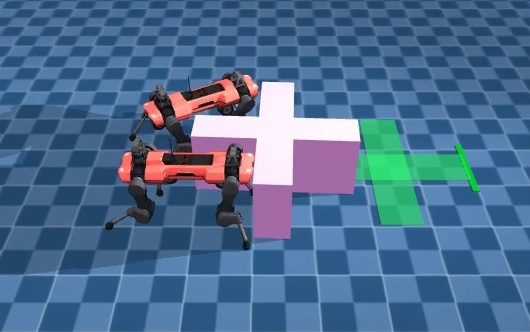}\end{minipage}
\caption{Left: MAPPO turns a 40\,kg long block on a 5\,m delivery. Right: IPPO pushes an 80\,kg L shape. Table~\ref{tab:pairs} also counts failures. Below: MAPPO on the dumbbell and IPPO on the plus, both at 80\,kg.}\label{fig:pairfilm}\end{figure*}

\subsection{Preserving solo pushing during joint training}
Warm-starting preserved the solo policy at the first update, but subsequent team rewards could move an actor far from its starting behavior. We saw this when runs began to collapse and additional reward tuning led to worse and worse performance dropping to under 25\%. To account for this we added a Kullback--Leibler (KL) penalty to each actor's PPO loss that discouraged actors from moving far away from the solo policy's velocity commands. On each observation it compares the actor's distribution of velocity commands with the distribution from a frozen solo actor seeing the corresponding solo inputs. The strength $\beta$ defines the amount of reliance the policy has on the solo pusher and keeps it grounded and keeps it from collapsing. Both distribution means are clipped before the comparison because the walker limits the commands it can take.

At iteration 3,000, increasing $\beta$ through $0$, $0.02$, $0.05$, and $0.20$ on the same seed gave delivery rates of 35.1\%, 55.9\%, 57.8\%, and 49.7\% respectively. Each setting used the same 576 trials (12 objects, four masses, four goals and three placements). The gain at a $\beta$ of $0.05$ compared to a $\beta$ of zero was 22.7 points with a 95\% confidence interval of [18.6, 26.9]. In a separate continuation, keeping the anchor gave 65.0\% delivery versus 22.9\% when it faded to zero, showing the importance of the KL grounding. This strong improvement led to a new incumbent which we kept for the rest of our evaluations with the KL regularization factor of $0.05$.

\subsection{Where joint training helped}
\begin{figure}[t]\centering
\includegraphics[width=\columnwidth]{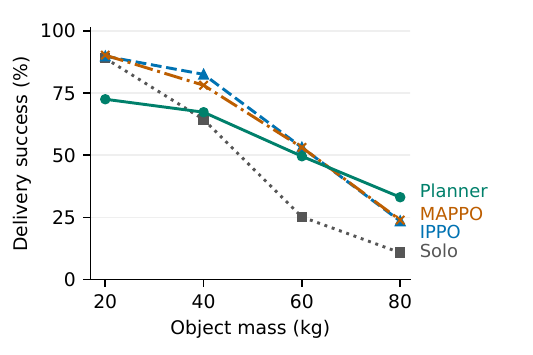}
\caption{Delivery success by mass on the full twelve-object benchmark. Each point pools 480 trials per system. Table~\ref{tab:pairs} breaks the three pair curves down by object.}
\label{fig:mass}\end{figure}

On the full twelve-object benchmark, IPPO and MAPPO delivered 62.2\% and 61.4\%, respectively. The clearest benefit of a teammate appeared as the load increased (Fig.~\ref{fig:mass}). At 20\,kg the solo pusher and both trained pairs were already close to 90\%. At 60\,kg, MAPPO and IPPO completed around 255 of 480 deliveries each, versus 121 for the solo pusher. Table~\ref{tab:pairs} shows where that gain came from. On the 60\,kg long block MAPPO completed 30 of 40 trials, versus 10 of 40 trials for the solo pusher. On the arch, MAPPO completed only seven while IPPO completed only 11, and both struggled to find the cooperation needed for this more complex object. Our initial response was to increase training on the failed objects, which also still included low performance on the cylinder. However, after much training we found little success in trying to sample more of the failing objects which motivated rethinking the method for cooperation. This gap motivated a new, more scalable approach that involved assigning the robots explicit places to push.

Figure~\ref{fig:pairfilm} shows where the trained robots position themselves during successful deliveries.

\begin{table*}[!t]\centering\small
\caption{Delivery success (\%) by object and mass. Each panel compares the three controllers at one mass. Each object uses 40 trials per mass. One delivery changes a cell by 2.5 points.}
\label{tab:pairs}
\begin{minipage}[t]{.48\textwidth}\centering\textbf{20 kg}\par\smallskip\begin{tabular*}{\linewidth}{@{\extracolsep{\fill}}lrrr@{}}\toprule Object & IPPO & MAPPO & Planner\\\midrule
Cube & 97.5 & 100 & 90\\
Long block & 97.5 & 100 & 87.5\\
Sphere & 92.5 & 95 & 100\\
Cylinder & 62.5 & 65 & 42.5\\
Arch & 55 & 72.5 & 92.5\\
Dumbbell & 100 & 100 & 67.5\\
T shape & 97.5 & 97.5 & 65\\
Beam & 95 & 77.5 & 52.5\\
L shape & 100 & 95 & 72.5\\
Split-friction block & 95 & 92.5 & 50\\
U channel & 100 & 100 & 87.5\\
Plus & 85 & 87.5 & 62.5\\
\midrule
All objects & 89.8 & 90.2 & 72.5\\
\bottomrule\end{tabular*}\end{minipage}\hfill
\begin{minipage}[t]{.48\textwidth}\centering\textbf{40 kg}\par\smallskip\begin{tabular*}{\linewidth}{@{\extracolsep{\fill}}lrrr@{}}\toprule Object & IPPO & MAPPO & Planner\\\midrule
Cube & 97.5 & 92.5 & 90\\
Long block & 100 & 100 & 75\\
Sphere & 90 & 92.5 & 95\\
Cylinder & 67.5 & 50 & 32.5\\
Arch & 52.5 & 57.5 & 92.5\\
Dumbbell & 82.5 & 65 & 65\\
T shape & 97.5 & 95 & 70\\
Beam & 67.5 & 52.5 & 35\\
L shape & 95 & 95 & 82.5\\
Split-friction block & 67.5 & 65 & 27.5\\
U channel & 97.5 & 92.5 & 75\\
Plus & 75 & 80 & 67.5\\
\midrule
All objects & 82.5 & 78.1 & 67.3\\
\bottomrule\end{tabular*}\end{minipage}\par\medskip
\begin{minipage}[t]{.48\textwidth}\centering\textbf{60 kg}\par\smallskip\begin{tabular*}{\linewidth}{@{\extracolsep{\fill}}lrrr@{}}\toprule Object & IPPO & MAPPO & Planner\\\midrule
Cube & 55 & 57.5 & 65\\
Long block & 70 & 75 & 60\\
Sphere & 90 & 92.5 & 97.5\\
Cylinder & 30 & 35 & 32.5\\
Arch & 27.5 & 17.5 & 72.5\\
Dumbbell & 45 & 52.5 & 65\\
T shape & 72.5 & 77.5 & 65\\
Beam & 15 & 15 & 2.5\\
L shape & 65 & 77.5 & 42.5\\
Split-friction block & 37.5 & 32.5 & 10\\
U channel & 77.5 & 57.5 & 52.5\\
Plus & 52.5 & 47.5 & 30\\
\midrule
All objects & 53.1 & 53.1 & 49.6\\
\bottomrule\end{tabular*}\end{minipage}\hfill
\begin{minipage}[t]{.48\textwidth}\centering\textbf{80 kg}\par\smallskip\begin{tabular*}{\linewidth}{@{\extracolsep{\fill}}lrrr@{}}\toprule Object & IPPO & MAPPO & Planner\\\midrule
Cube & 10 & 12.5 & 12.5\\
Long block & 35 & 42.5 & 45\\
Sphere & 95 & 95 & 95\\
Cylinder & 30 & 27.5 & 27.5\\
Arch & 7.5 & 2.5 & 50\\
Dumbbell & 15 & 15 & 30\\
T shape & 27.5 & 20 & 35\\
Beam & 2.5 & 0 & 0\\
L shape & 12.5 & 27.5 & 25\\
Split-friction block & 5 & 2.5 & 0\\
U channel & 10 & 15 & 40\\
Plus & 32.5 & 27.5 & 37.5\\
\midrule
All objects & 23.5 & 24 & 33.1\\
\bottomrule\end{tabular*}\end{minipage}
\end{table*}
\begin{figure*}[!t]\centering
\begin{minipage}[c]{.49\textwidth}\centering\includegraphics[width=\linewidth,height=.30\textheight,keepaspectratio]{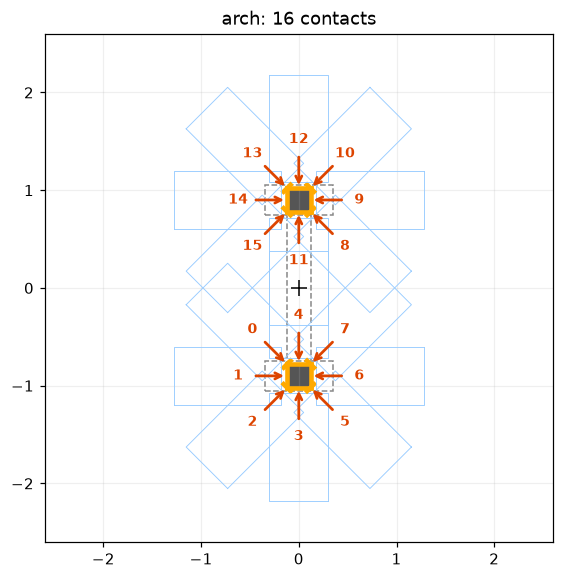}\end{minipage}\hfill
\begin{minipage}[c]{.49\textwidth}\centering\includegraphics[width=\linewidth]{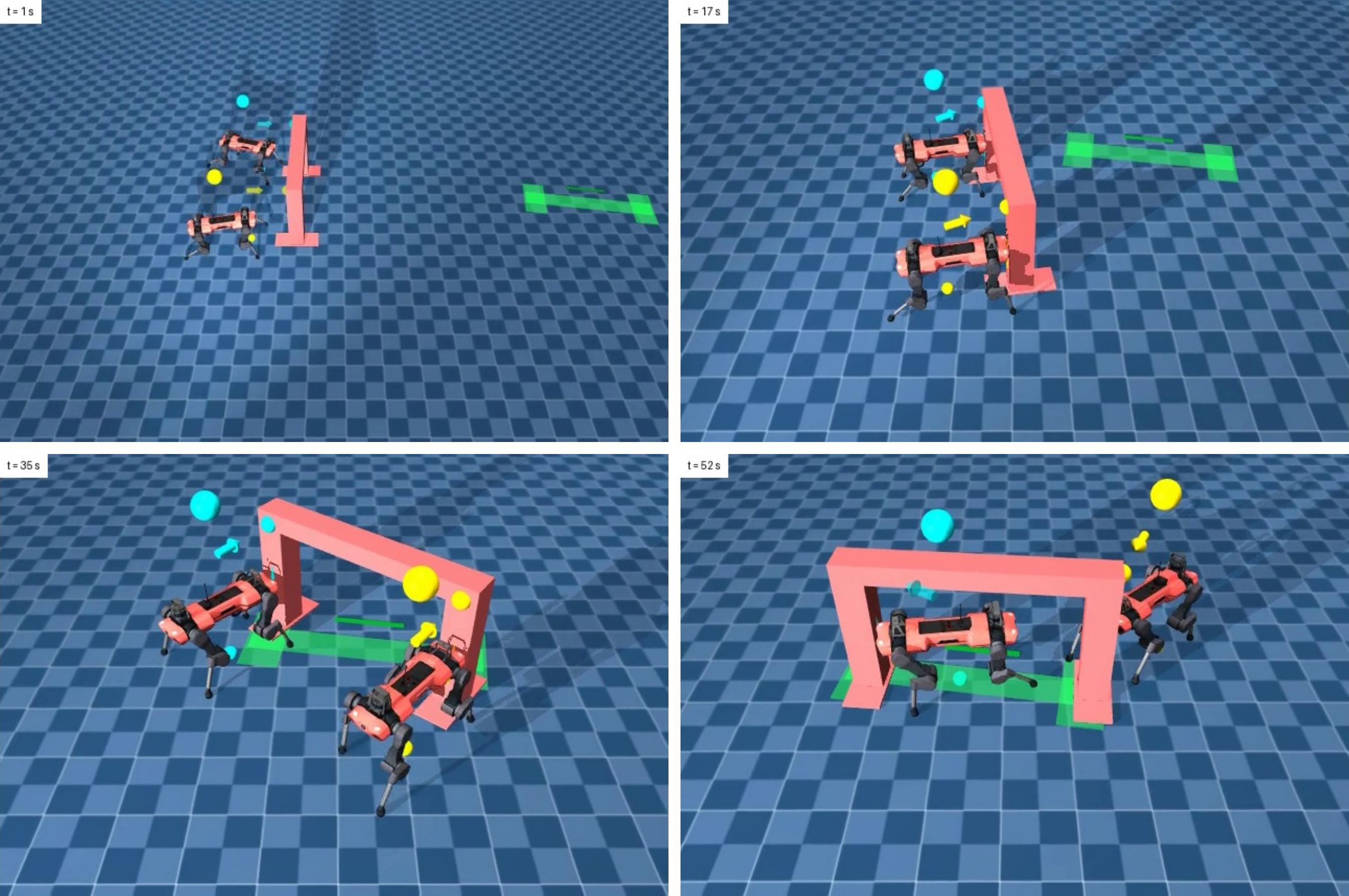}\end{minipage}
\par\smallskip \begin{minipage}{.49\textwidth}\centering\includegraphics[width=\linewidth]{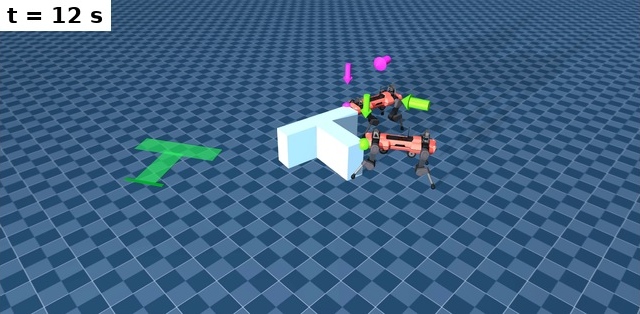}\end{minipage}\hfill\begin{minipage}{.49\textwidth}\centering\includegraphics[width=\linewidth]{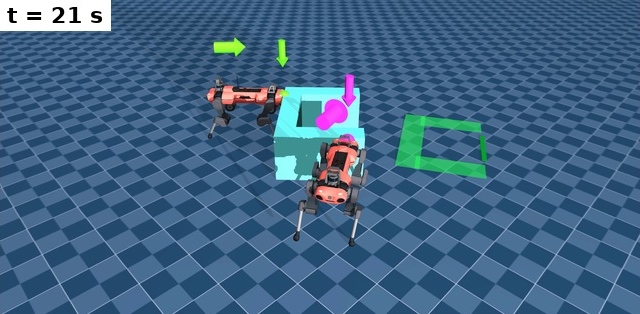}\end{minipage}
\caption{Left: candidate contact locations and directions on the arch. Right: the pair executes an 80\,kg far turn. A useful push must be physically reachable from the robots\textquoteright\ starting positions. Below: full evaluation frames for the 80\,kg T shape (12\,s) and U channel (21\,s). The colored arrows show the planner assignments for the two robots.}\label{fig:archpair}\end{figure*}

\section{Planning Contacts for Two Robots}
A common choice for a planner trying to push an object is to push at the center of mass. For an arch, this means often walking straight through the middle and through the doorway. Instead, the planner considers contact candidates on the object's physical surfaces by generating candidate contact points from its shape. Given the remaining position and heading error, it computes the translation and rotation it wants next. It searches ordered pairs of contacts, one per robot, subject to stance separation. For each feasible assignment $a$, the planner minimizes
\begin{equation}
J(a)=r(a)+w_t\max\{t_1(a),t_2(a)\}+w_s n_{\rm leave}(a).
\end{equation}
We set $r$ as the predicted mismatch between the motion requested and the push the pair can produce. For example, if the object is near the goal but off in orientation and a candidate pair will push the object straight, it will get a high $r(a)$, while a pair that turns the object will get a low $r(a)$. $t_i$ is robot $i$'s estimated travel time to the contact placements which we take the max over since we are limited by the slowest robot. $n_{\rm leave}$ counts robots leaving an active contact. We charge for departure since it most likely adds to time and also leads to less cooperation if a single robot is pushing and the other is replanning.

The search evaluates the best contacts to choose where to send each robot to push. A learned controller must still get each robot there and maintain pressure, which is the abstraction our walkers give. Its contact information includes its assigned point, push direction and leverage about the object's center of mass, and the other robot's assigned point. The planner outputs velocities that each robot follows via its trained walker, which keeps a clear abstraction and allows for future iteration on walkers and planners. Figure~\ref{fig:archpair} shows the distinction between candidate contacts and a pair actually executing a delivery. An important consideration here is that we assume we know the shape of the object previously. For a real-world application, this could start naive with a mapping from Gaussian splatting which we could imagine the robots can jointly reconstruct using their positions and cameras to create a full view of the object. We assume this as privileged information but this could very well be accessed in the real world and raises a possible continued experiment where robots only see part of an object and have to create candidate pairs from what they can see. We propose this as a future extension more for real-world deployment.

\subsection{Where explicit contacts helped and where they failed}
\begin{figure}[!t]\centering
\includegraphics[width=\columnwidth]{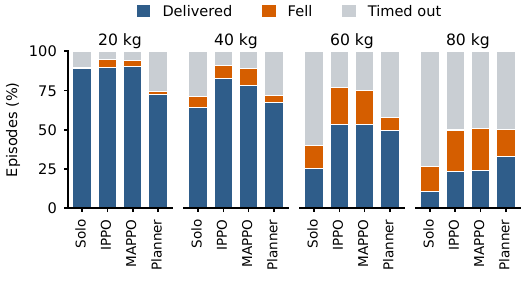}
\caption{Outcome of every episode on the twelve-object benchmark, split by mass. Each bar pools 480 trials (twelve objects, four goals and ten placements). A fall means at least one robot fell. At 60 and 80\,kg, most of the planner's failures are timeouts rather than falls, while the trained pairs fall in roughly a quarter of episodes.}\label{fig:outcomes}\end{figure}

At 60\,kg the planner delivered the arch in 29/40 trials, compared with 11/40 for IPPO and 7/40 for MAPPO. At the same mass the ranking reversed on the split-friction block, where the planner delivered 4/40, IPPO 15/40, and MAPPO 13/40. An assumption we make is the lack of information or a strong representation may have caused this. Averaged over the full benchmark, the planner delivered 55.6\%, which came out to be lower than the MAPPO and IPPO outcomes. However, at 80\,kg it led with 159/480 deliveries, against 113 for IPPO and 115 for MAPPO. At 60\,kg, at least one robot fell in 8\% of planner trials, versus 24\% for IPPO and 22\% for MAPPO (Fig.~\ref{fig:outcomes}). The decrease in falls shows that at 60\,kg, the planner does not necessarily fail but times out more often, which likely means the performance is better than MAPPO and IPPO since the unrealized timeouts can turn to successes with more time. We discuss this further in Section IX, part C. The planner performs best at higher weights, where it outperforms MAPPO and IPPO and at medium weights has fewer falls by about 15 percentage points. 

For the horizontal cylinder we changed the planner's model to make rolling across the cylinder's axis easier than sliding along it. At a force budget of 250\,N per robot, the fraction of workable test pushes that produced the intended motion under directly applied forces rose from 75\% to 100\%. With actual robots walking to the contacts, the modified planner delivered 38\% and 23\% on two placement seeds, versus 31\% and 38\% originally (four masses, four goals, three placements per seed). The robots pushed simultaneously only about 15--19\% of the time. Improving the model of the object alone did not yield a consistent delivery gain. For these cases, the next question is whether the team can reach and sustain the selected contacts.

\subsection{Recovering from failed contacts during final alignment}
\begin{figure*}[!t]\centering
\includegraphics[width=.88\textwidth]{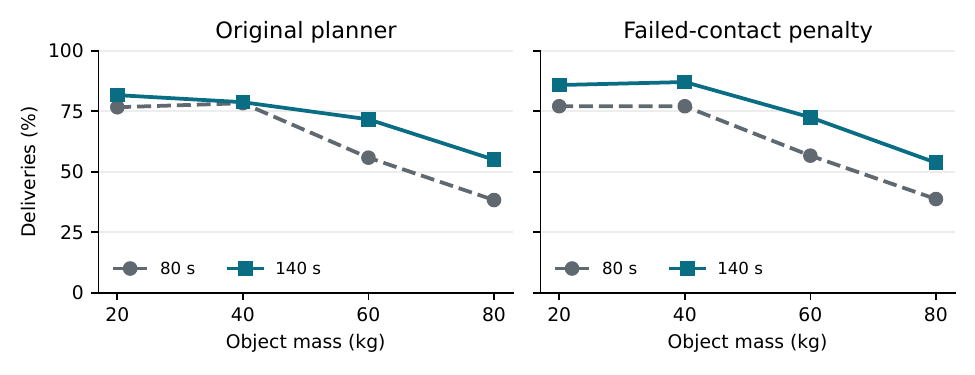}
\caption{Delivery with 80 or 140 seconds to finish. Each point includes ten shapes, four goals and three placements at one mass, run twice. The extra time helped both planners most at 60 and 80\,kg. At 140\,s, the penalty's largest gains over the original were at 20 and 40\,kg.}\label{fig:time}
\end{figure*}

Two tests show why a plausible contact can still fail. We set a test that focused on turning the long block by keeping it at the goal and only offsetting its heading. On ten 80\,kg clockwise turns of $81^\circ$, the original planner repeatedly detected a stall and never switched contacts. We use information on failed or stalled contacts to penalize pairs that fail. The delivery version acts near the goal after two 2\,s windows with both robots pressing and little heading gain. We focused our testing on development turns where we found the exact-pair memory gained 10.9 points, penalizing similar pushes gained 11.2, and forcing one switch gained 5.0. We also test between mirrored turns to verify that our policy does not have a bias since many objects are symmetric and can be pushed in 2 legal orientations (dumbbell, beam, etc.), while some even have 4 (plus). On fresh mirrored turns spanning the arch and long block (two objects, two masses, four turns, ten placements), success rose from 72.5\% to 86.2\%. On the 160 basic turns, success rose from 80.0\% to 86.9\%. On ordinary ten-shape deliveries, two repeats of the 480-task benchmark yielded 62.3\% and 62.4\% for the original and modified planners at 80\,s and 71.8\% and 74.8\% at 140\,s (Fig.~\ref{fig:time}). This contact-penalizing setup proved effective as time horizons increased since the biggest gains were in the small turns that came at the end of the movement which greatly improved performance.

\begin{figure}[!ht]\centering
\includegraphics[width=.91\linewidth]{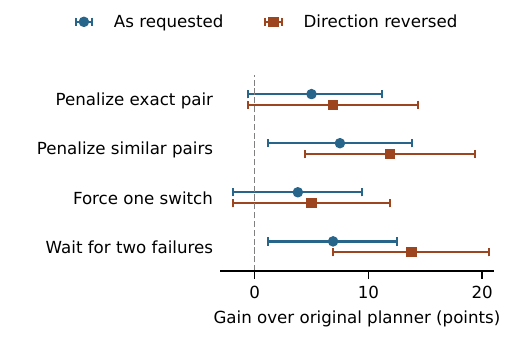}
\caption{What should the planner do when both robots press but the object barely turns? From top to bottom, it can penalize the exact contact assignment, also penalize nearby assignments on the same faces, force one switch to a different assignment, or wait for two failures' worth of evidence before penalizing the exact assignment. Each point compares against the original planner on 160 matched starts, using either the original angles or their opposites. Whiskers show paired 95\% intervals. Zero means equal success.}\label{fig:turnarms}\end{figure}

The penalty adds the recent failure of a contact pair to its cost in the same search that compares travel time and predicted object motion. Within 0.5\,m of the goal, with more than $15^\circ$ left to turn, the planner measures how much heading error the team removes while both robots press for two seconds. We found that many of the failed movements were simply because the robots continued to try the same movements, which led to timing out, while realistically a repositioning or other selection could have resulted in completion. For this we define a failure as a push with no gain towards the objective while minor turns are counted as a partial failure. We use these failures to try a new candidate after two failures. Since in our objective we had symmetric objects which meant that objects could be turned either direction and still make it to the goal position, we had the contact planner plan pushes in the counterclockwise direction and then try it reversed to check if performance changed and were surprised to find a measurable difference we had not taken into account in the improvement for the two-failure case by going clockwise (Fig.~\ref{fig:turnarms}).

Extra time gives a team that changes contacts near the goal a chance to walk into its new stance and finish turning. In the first repeat, the penalty changed a decision on 12\% of deliveries at 80\,s and 15\% at 140\,s. The mean number of changed decisions per start rose from 0.29 to 0.66. Both planners gained about 15--17 points on the 60 and 80\,kg loads with the longer deadline. At 140\,s the clearest advantage specifically from the penalty was at 40\,kg, where delivery rose from 78.8\% to 87.1\% (paired gain 8.3 points, 95\% interval 2.5 to 14.2). The T shape showed the largest gain by object (Table~\ref{tab:penaltyshape}). These results support a benefit during final alignment. How much of the deadline gain comes from switching contacts, as opposed to allowing a slow push to finish, remains uncertain. Falls were recorded in 7.7\% and 6.2\% of the two 140\,s penalty runs, compared with 5.4\% and 5.8\% for the original planner. This possible cost was not tested separately.

\begin{table}[!ht]\centering\small
\caption{Delivery success (\%) on the ten-shape deadline benchmark. Each object contributes 48 tasks (four masses, four goals and three placements), each run twice per planner and deadline.}\label{tab:penaltyshape}
\begin{tabular}{lrrrr}\toprule
 & \multicolumn{2}{c}{80 seconds} & \multicolumn{2}{c}{140 seconds}\\
\cmidrule(lr){2-3}\cmidrule(lr){4-5}
Object & Original & Penalty & Original & Penalty \\ \midrule
Arch & 71.9 & 68.8 & 83.3 & 77.1 \\
Cube & 75.0 & 80.2 & 79.2 & 85.4 \\
Cylinder & 34.4 & 34.4 & 38.5 & 44.8 \\
Dumbbell & 60.4 & 60.4 & 75.0 & 66.7 \\
L shape & 60.4 & 67.7 & 71.9 & 79.2 \\
Long block & 46.9 & 52.1 & 70.8 & 76.0 \\
Plus & 46.9 & 43.8 & 57.3 & 67.7 \\
Sphere & 89.6 & 88.5 & 92.7 & 87.5 \\
T shape & 67.7 & 59.4 & 71.9 & 83.3 \\
U channel & 69.8 & 68.8 & 77.1 & 80.2 \\
\midrule
All objects & 62.3 & 62.4 & 71.8 & 74.8 \\
\bottomrule\end{tabular}\end{table}

\begin{figure*}[!t]\centering
\begin{minipage}[c]{.49\textwidth}\centering\includegraphics[width=\linewidth,height=.30\textheight,keepaspectratio]{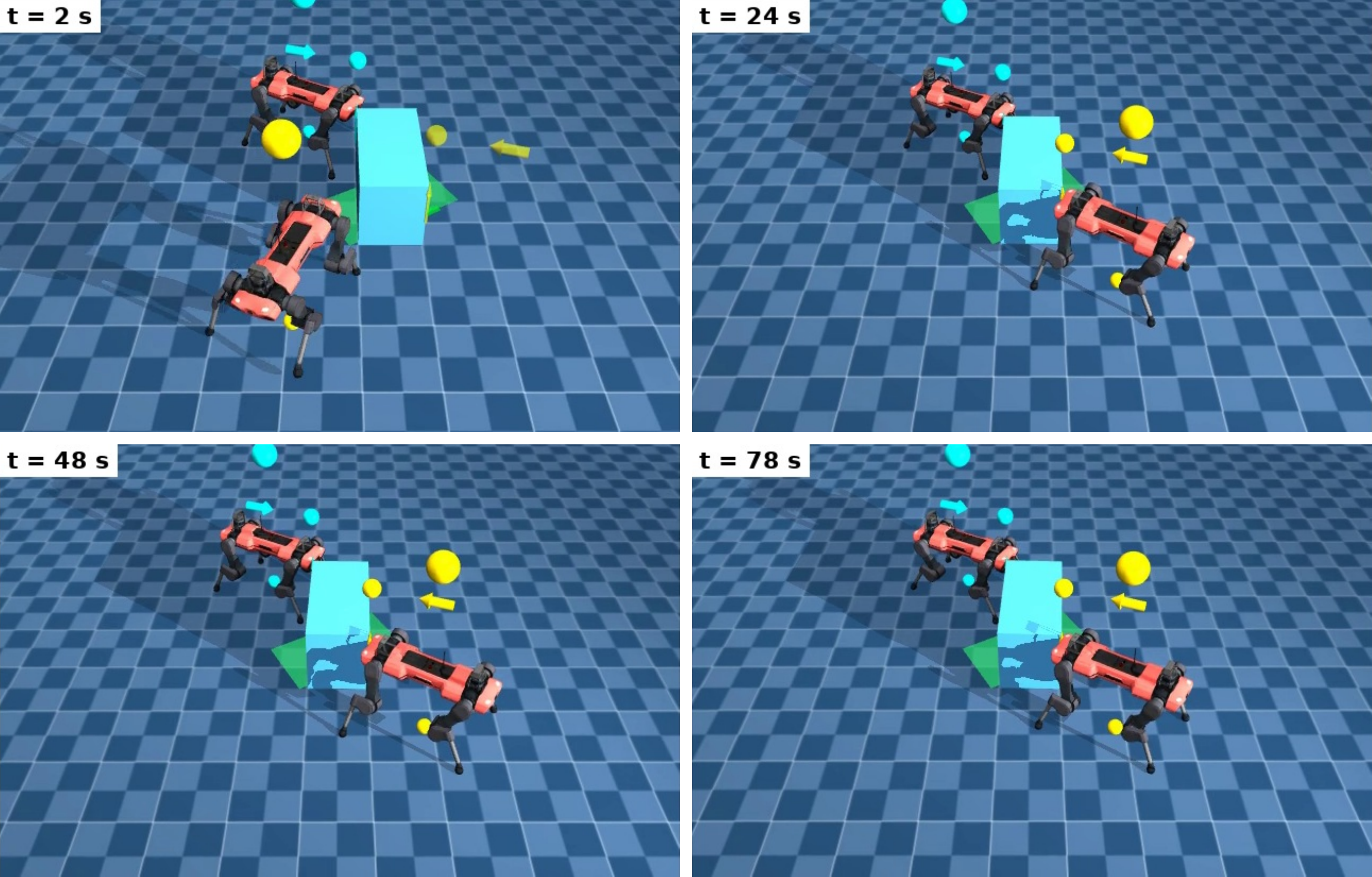}\end{minipage}\hfill
\begin{minipage}[c]{.49\textwidth}\centering\includegraphics[width=\linewidth]{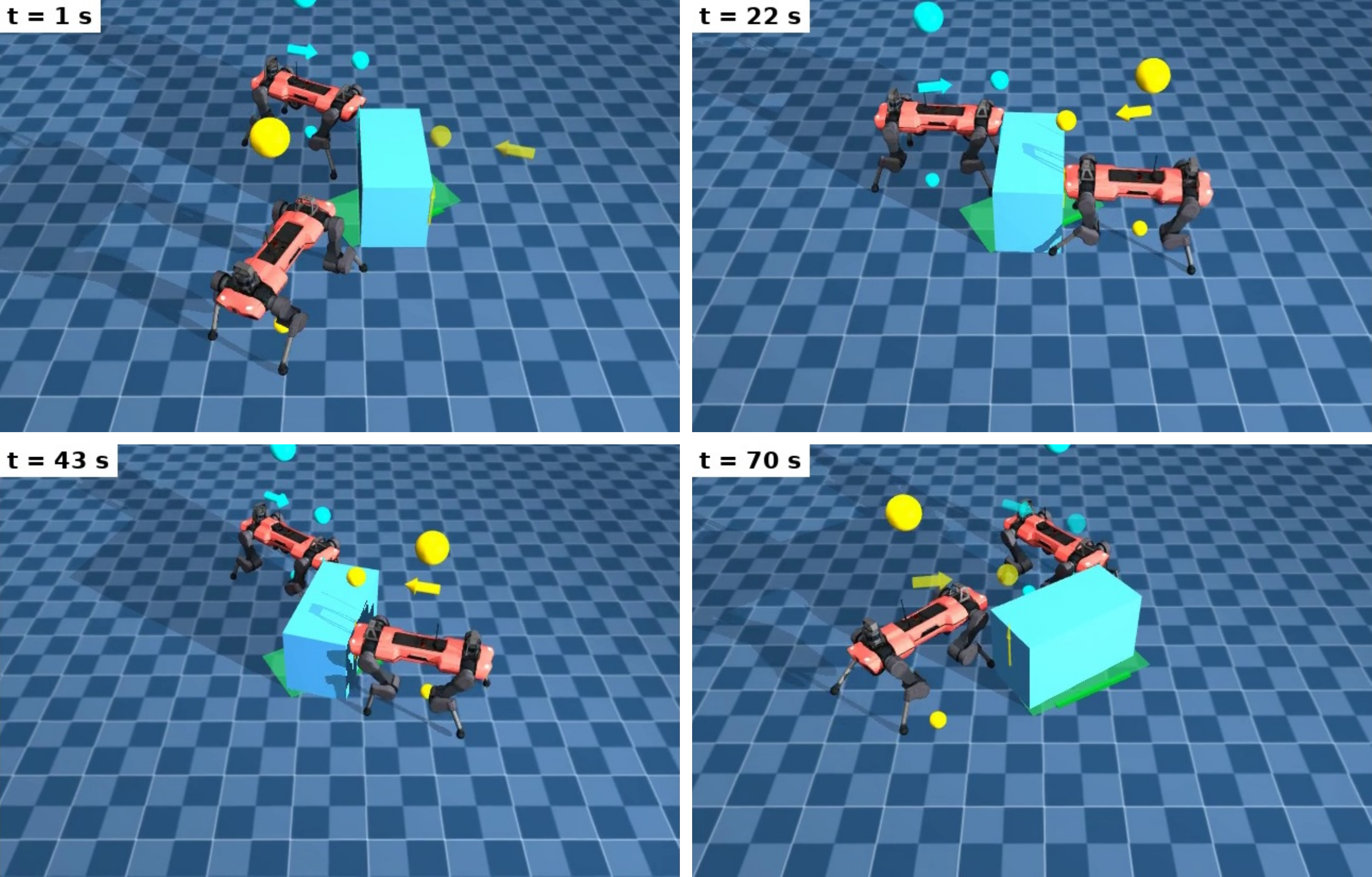}\end{minipage}
\caption{A long block at 80\,kg starts at the target position with $60^\circ$ of heading error. The original planner retains the diagonal corners and times out (left). After two failed windows one robot moves to a long face and the block turns (right).}\label{fig:stall}\end{figure*}

Figure~\ref{fig:stall} shows the specific contact change behind the turning result.

\subsection{Can two robots learn where to push from experience?}

Consider two robots pushing an arch toward a goal on the left. Pushing on opposite pillars gives the robots room to work, but each robot still has to choose which face or corner to push. Using our collection of differently shaped objects, we set out to find if the robots could discover a useful pair of contacts by trying different combinations. We asked how much it mattered whether each robot could see what its other choices would have earned. The chosen contact points were held fixed for the delivery and allowed the robots to adjust their walking commands as the objects moved. In our main delivery experiment we allowed the planner to change its positions by repeating its search.

We recorded the outcomes of 3,139 simulated pushes across 60 combinations of shape, goal, and mass (40 or 80\,kg). We built one table per shape, goal, and mass combination. Rows gave the first robot’s contact, columns gave the second robot’s contact, and each entry was the pair’s mean score across starting placements. Half the episode score came from successful delivery and half from how close the object finished to its target position and heading. On each of the tasks and random seeds, we had each algorithm play 2,000 rounds using recorded outcomes.

We looked into three methods that could see how the team would have scored if one robot had changed contact while its partner kept the same contact. \emph{Regret matching} made a contact more likely when switching to it would have improved the team's score over previous rounds. \emph{Regret matching plus} used the same comparison but reset negative accumulated regret to zero after each round. \emph{Hedge} gave more weight to contacts that had earned higher scores against the partner's past choices~\cite{hedge}.
\emph{EXP3} used a bandit setup with less information where each robot observed only the shared score of the pair actually tried, simulating many real interactions. 

\begin{figure}[!ht]\centering
\includegraphics[width=\columnwidth]{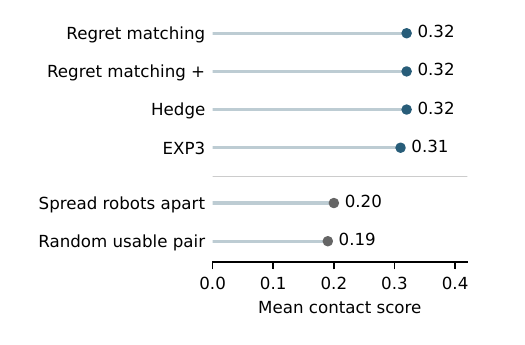}
\caption{Can experience improve where a pair pushes? Each method picks two contacts and faces new starts for the same tasks. The score gives equal weight to delivery and final pose accuracy (maximum 1). Methods that learned from previous pushes scored 0.31--0.32, compared with 0.19--0.20 for the two fixed rules. EXP4 was evaluated separately on whether to recruit a helper in efforts towards our $k+1$ idea, which we go into in our recruitment section.}\label{fig:contact-game}\end{figure}

The difference was clearest during learning, where the most frequently played pair was the highest-scoring pair in the recorded table in 88--93\% of runs for the three full-feedback methods, versus 52\% for EXP3, the bandit method. A full-feedback robot could compare several alternatives after one round while EXP3 had to try an alternative to obtain evidence about it. However, in fresh starting placements of the same tasks, the selected pairs earned similar mean scores with 0.32 for each full-feedback method and 0.31 for EXP3. On the other hand, a rule that focused on spreading the robots apart scored 0.2, and 0.19 for a rule that chose a random usable pair (Fig.~\ref{fig:contact-game}). The random and spaced options give us a baseline and point to whether our options are substantially better than uninformed cases. Thus even feedback from only the attempted push was enough to find useful contacts on familiar tasks. In a separate test on unseen shapes, a predictor trained on the other shapes averaged 0.19, the same score as the random-pair baseline. 

\section{When Should the Team Recruit Another Robot?}
\subsection{When Do Two Robots Need Help?}
A pair pushing a heavy object may need more force. A third robot can supply that force only if it can reach a useful surface while the other two continue pushing. We use the motivation for adding a second robot to explore the benefit and drawback of recruiting an additional robot to complete tasks.
\subsection{Does increasing to three robots improve delivery?}

The first question we had was whether simply increasing the number of robots always helps. We test this by starting every delivery with three robots. We compared separately trained two- and three-robot policies on the same tasks. Each mass group contained 360 deliveries across ten shapes, four goals, three starting placements, and three masses. We saw firsthand how more robots were most helpful in the heavier case, so we report the lighter and heavier loads separately.

\begin{table}[!ht]
\centering
\caption{Delivery success when all robots start together. Within each
row, the pair and trio face the same 360 tasks.}
\label{tab:pair-trio-start}
\begin{tabular}{llrr}
\toprule
Training method & Object mass & Two robots & Three robots \\
\midrule
MAPPO & 20--60\,kg  & 76.7\% & 58.1\% \\
IPPO  & 20--60\,kg  & 78.3\% & 55.6\% \\
MAPPO & 80--120\,kg & 19.2\% & 24.7\% \\
IPPO  & 80--120\,kg & 18.3\% & 16.4\% \\
\bottomrule
\end{tabular}
\end{table}

At lighter loads, both trained pairs completed roughly three quarters of their deliveries, and both trios completed fewer. At heavier loads, where the pairs succeeded less than one time in five, only the MAPPO trio improved on its pair (Table~\ref{tab:pair-trio-start}). We see that there is no discrete point where a trio properly outperforms a duo and raise the idea of recruiting a ``helper'' when needed. Previously, our trainings were focused on set team sizes from initialization, which brings problems in setting rewards. We run into the issue of a lazy helper where a robot stalls doing movements not actually contacting the objects. However, when we try to bring robots to work by introducing work-based rewards, we run into issues with robots doing little useful work or at times working against other robots. For this we evaluate the value of an added helper to an \emph{ongoing push}.

\subsection{What should the helper do when it arrives?}

In a custom team example, the robots can decide from the start what each will do. However, in the case of a recruited robot, the robot needs to have a clear way to help the push as the robots continue to perform as a duo. We tested two ways for a third robot to join a pair after 10\,s. In the first, the two robots kept their assigned contacts and the helper took the highest-scoring vacant contact. The idea behind this was an extraneous group approach where the helper entity is not considered part of a team but rather an external helper meant to work around the team. In the second, the planner evaluated assignments for all three robots together. This brings the helper robot as a member of the team, which, unlike the extraneous helper case, brings an explicit integration into the team.

On the 80\,kg tasks, the choice changed whether recruitment helped at all. Assigning the helper a vacant contact reduced delivery success relative to continuing with two robots, by 2.6 and 4.5 percentage points on two sets of starting placements. Planning the three contacts together increased success by 18.4 and 10.0 percentage points on those same sets. From this we saw that the integration of the helper robot into the team was the best option. However, the extraneous robot question still deserves more investigation since we view this as an incredibly scalable system. It allows an inductive increase in teams where each helper $k+1$ is focused on helping the team of size $k$ which could also introduce an interesting mix of objectives. For example, could an odd helper have a different focus like in our case evaluating rotational focuses while even robots focus on improving translational objectives? This could possibly optimize multiple objectives over multiple robots rather than a single objective over multiple robots.

\subsection{How do we tell whether a particular push needed help?}

\begin{figure}[!ht]\centering
\includegraphics[width=\columnwidth]{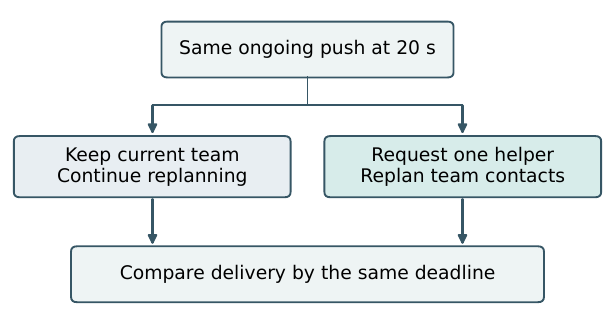}
\caption{The dispatcher chooses whether to request one more robot. The contact planner chooses where each robot should push. Only simulation supplies both delivery outcomes for the same decision.}\label{fig:decision}\end{figure}

A successful three-robot delivery is ambiguous since the original pair might have finished on its own. To measure what the helper contributed, we saved the state of an ongoing push and ran two continuations
(Fig.~\ref{fig:decision}). In the first we let the pair continue while in the second, the team requested a third robot. For realism we penalize the addition of the third robot since recruitment means the robot needs time to get to its position and actually provide helpful work. Since the robot does not start with the group, we model this wasted time that the pair would not have had as a penalty.

If only the recruited team finished, we counted a \emph{rescue}. If only the original pair finished, we counted a \emph{disruption}. If both finished or both failed, recruitment made no difference to the delivery outcome. The net gain from requesting help is therefore the fraction of rescues minus the fraction of disruptions. We tested this across simulators to test seed differences and validate effectiveness. This gives us the target of introducing a helper in an otherwise failing process while holding back help in tasks that could complete without it.

Write $Y_0$ for delivery after staying and $Y_1$ for delivery after requesting help. The difference $Y_1-Y_0$ is $+1$ for a rescue, $-1$ for a disruption, and zero when both branches agree. We fit two logistic models to predict delivery under each of the decisions, which would be additional robot or base group. At deployment both see the same current push $h$: remaining distance and heading, object motion, progress, contact force, and time since progress. The confirmed pair rule also receives the mass and object identity. Its estimate of the benefit of calling is
\begin{equation}
\widehat\Delta(h)=\widehat P(Y_1=1\mid h)-\widehat P(Y_0=1\mid h).
\end{equation}
An important part here is not simply adding a robot in a process that would fail with or without help. Learning a system that adds a robot only if it would truly help is important since, realistically, a failed team could hurt more robots than a smaller failed team.

\begin{figure*}[!t]\centering
\begin{minipage}[c]{.49\textwidth}\centering\includegraphics[width=\linewidth,height=.30\textheight,keepaspectratio]{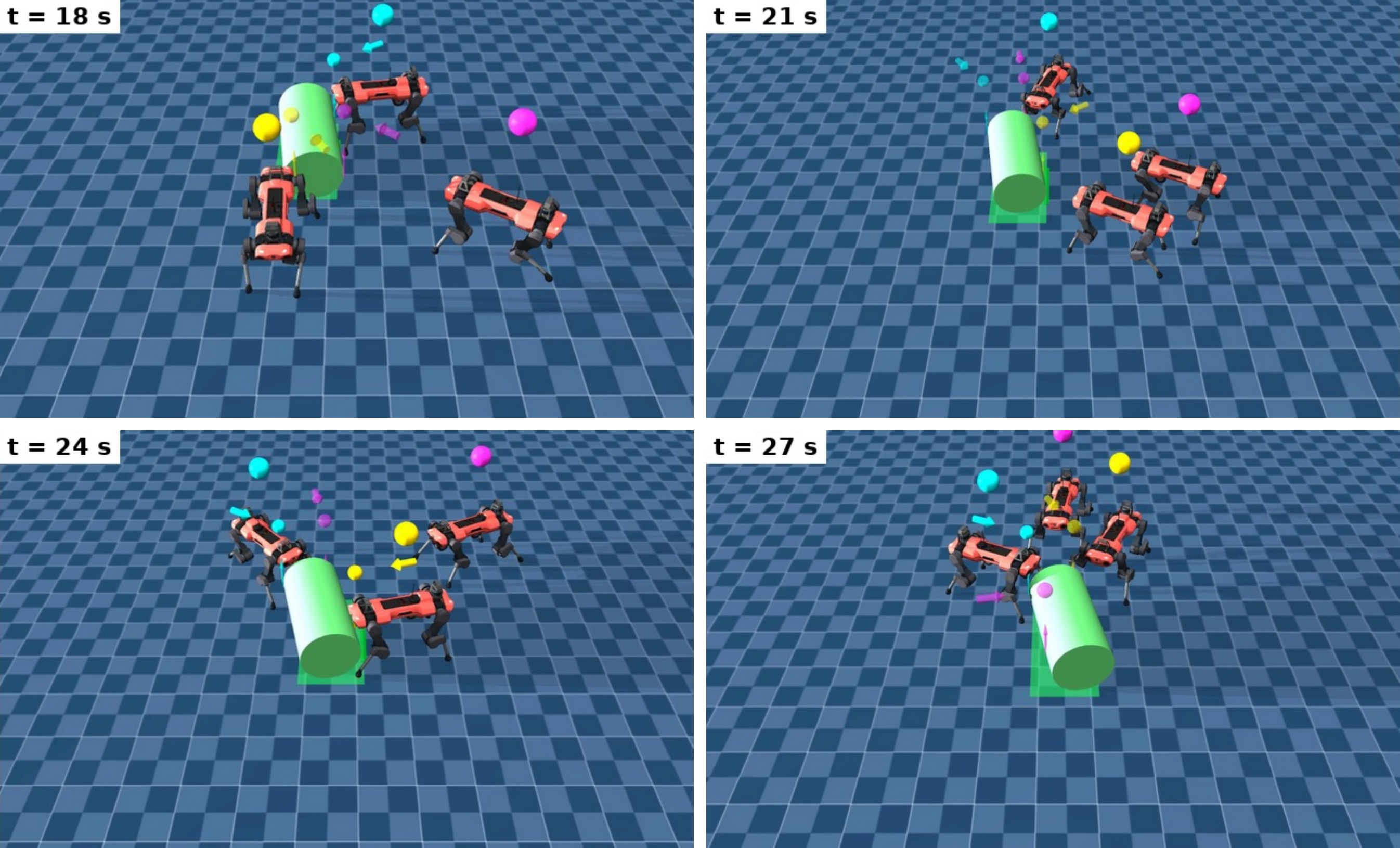}\end{minipage}\hfill
\begin{minipage}[c]{.49\textwidth}\centering\includegraphics[width=\linewidth]{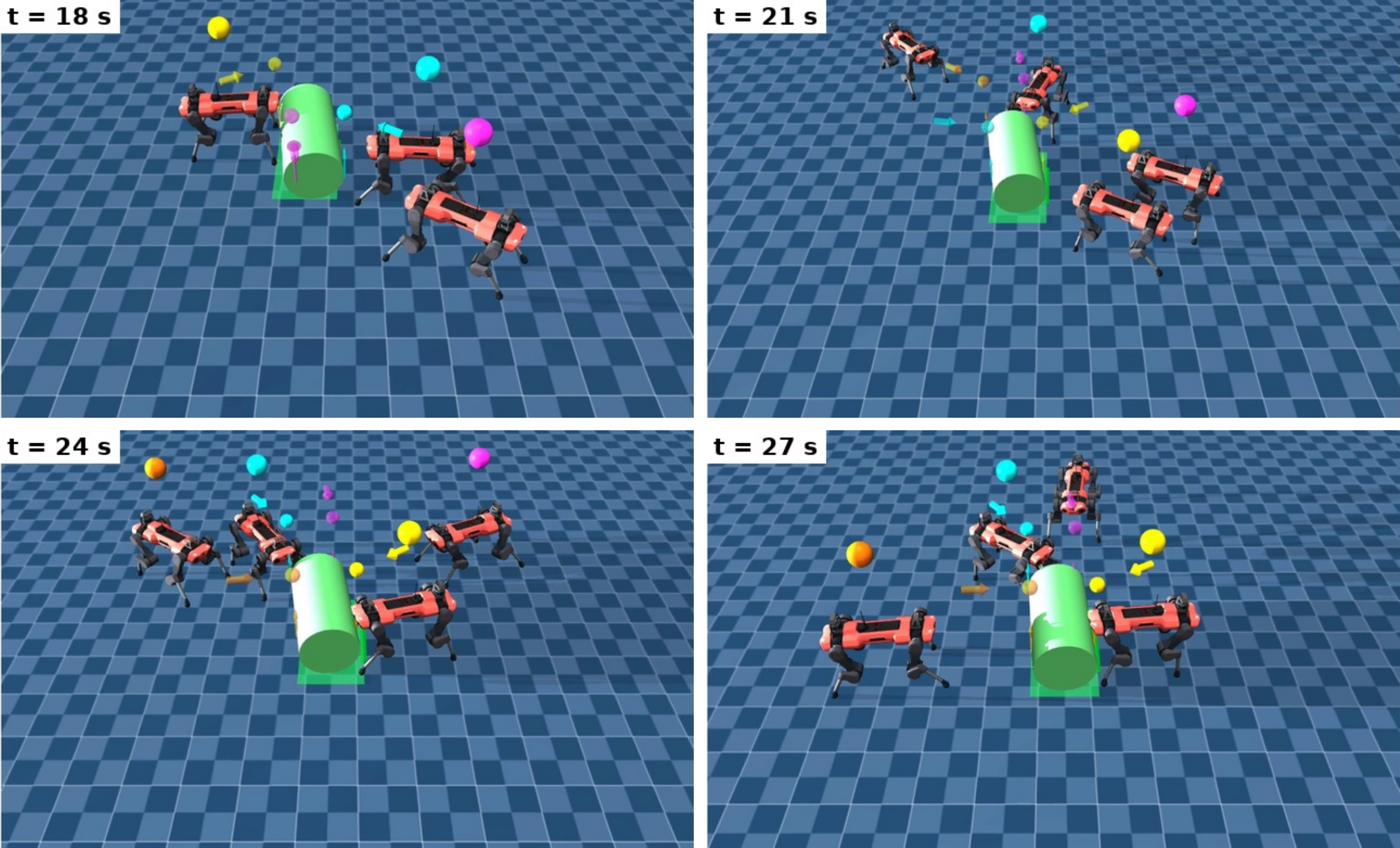}\end{minipage}
\caption{A fourth robot rescues a 40\,kg cylinder delivery. The trio times out (left). After robot 4 joins at 20\,s, the matched continuation finishes at 27.1\,s (right). This illustrates a rescue despite the negative average effect.}\label{fig:rescue}\end{figure*}
\subsection{What the pair learned}
In a separate learned solo-to-pair test, help at 8\,s gained 9.0 delivery points over all starts [6.7, 11.5]. We set the experiment by starting with a single robot and allowing the addition of robot 2 at 8\,s and adding robot 3 at 20\,s. This scripted solo pusher delivered only about 8\%, so its first decision offers little information about when to continue alone. Table~\ref{tab:solo} evaluates the trained solo policy.

We therefore tested the decision for pairs still pushing at 20\,s. We tested across ten shapes, five masses (20--100\,kg), four goals, and three placements for 600 tasks per seed. Of 3,600 starts on six seeds, 3,388 reached an eligible pair decision. Table~\ref{tab:dispatch} reports the three pre-specified tests. Within each mass, the higher-ranked half gained 11.9 points more from the helper than the lower half. For our runs we set a cost of 0.1 delivery units per helper request and found that the learned rule recruited on 49\% of decisions versus 80\% for the mass-only rule. Their delivery rates were 63.4\% and 65.0\%, respectively. The learned push rule found a similar delivery rate while saving robots through a smarter push-based rule saving pushes by recruiting around 40\% less than a mass-based rule.

\begin{table}[!ht]\centering\small
\caption{Frozen pair rule on six fresh placement seeds. Intervals are paired 95\% bootstrap intervals over tasks.}\label{tab:dispatch}
\begin{tabular}{@{}p{.55\columnwidth}rr@{}}\toprule
Comparison & Estimate & 95\% interval\\\midrule
Extra deliveries per 100 requests vs mass and object, 10\% budget & $+3.1$ & [$-3.7,10.0$]\\
Higher vs lower ranked halves, difference in helper gain (points) & $+11.9$ & [$9.0,15.2$]\\
Payoff vs mass rule per 100 decisions, cost $0.1$ & $+1.5$ & [$0.7,2.4$]\\\bottomrule
\end{tabular}\end{table}

\subsection{Full feedback and bandit feedback}
Branching lets us hide outcomes to test what a team could learn when it sees only the action it took. In full information cases, the planner sees all outcomes but in reality, deployments do not have the luxury of knowing what would have happened with or without help. For this we set each candidate rule to decide whether or not to recommend continuing or sending a helper. For example, a rule can compare the remaining time with the time needed at the current rate of progress and decide that an additional robot is needed. We score a rule by delivery minus $\lambda$ times robots added, using $\lambda\in\{0,0.05,0.1,0.2\}$. Recruitment hedge updates each rule using all recorded outcomes with knowledge of all branch outcomes. Recruitment EXP3 samples one whole rule and sees its payoff. Recruitment EXP4 combines the rules' advice at each decision and updates from the path actually taken. Multiple rules can share credit when they recommend the same action~\cite{hedge,auer}.

We report regret as the average payoff lost per task relative to the best rule on the same training sequence. Across reported settings, regret was 0.010--0.018 for Hedge, 0.055--0.090 for recruitment EXP4, and 0.077--0.190 for recruitment EXP3. Sharing the rules' advice reduced the cost of partial feedback. The delivery rates in Table~\ref{tab:dispatch} come from the separately trained two-outcome predictor. In a mass-blind comparison at cost 0.1, a fitted predictor trailed the known-mass table by 1.3 payoff points [$-3.4,0.9$]. Those data do not establish that the team inferred the mass.

\subsection{Does the rule transfer to a fourth robot?}
A separate tree begins with two robots and permits a third at 8 or 20\,s and a fourth at 20\,s. Two untouched seeds yielded 941 pair decisions and 920 trio decisions on the corrected implementation. Among pairs, always requesting the third robot raised delivery by 12.1 points [9.1, 15.1]. However, among trios, always requesting a fourth robot reduced delivery by 10.3 points [$-13.4,-7.3$]. Repeating the stay decision changed it by only $-0.2$ points.

The transferred ranking gave an improvement of $-1.8$ points [$-8.2,4.5$]. Its threshold requested help on 44\% of eligible trios and lost 8.5 payoff points per 100 decisions compared with never asking. A threshold trained on four-robot data chose to stay at three. Figure~\ref{fig:rescue} shows why even that result admits individual exceptions.

\section{Discussion and Continuation}

Through this project we created multiple tests across various different methods and were able to push the ability of teams through the choices in our objects. However, a goal we set out to prove was the point of the additional help of a single robot. We tried enlarging the objects at fixed mass to give the robots more surface to share to test if the issue was crowding and size of objects. Across enlarged-object trials at 20, 60 and 100\,kg, delivery averaged 29\% with two robots, 53\% when a third was requested, and 46\% when a fourth was also requested (Table~\ref{tab:scale}). More room alone did little to make a fourth pusher useful on average. In a separate development study of 1,417 eligible trios, a persistent fourth robot delivered 53.3\% versus 63.5\% for staying at three. Withdrawing it within 0.75\,m of the goal recovered delivery to 59.6\%. A hypothesis we had was that crowding of the planner and robots walking into each other resulted in the ``too many chefs in the kitchen'' issue. To test this we allowed the planner to teleport robots to see if issues in coordination and planning were the bottlenecks or if the actual task was the issue.

\subsection{Does placing the fourth robot at its contact help?}
For testing our idea on the addition of a helper in larger groups, we tested the comparison on ten shapes at 20, 60 and 100\,kg. We kept our four starting configurations, three repeats and five placement seeds for a total of 1,800 tasks at each object size. We tested with an A/B setup with the trio continuing their push alone and comparing it with robot 4 walking to its assigned stance. The navigation served as a challenge as we found that the more robots there were, the more collisions came and the higher a need for priority was. We also evaluated a teleport option, which we put as ``place if clear,'' to remove the navigation part to see if delivery improved when skipping its approach.

\noindent\begin{minipage}{\columnwidth}\centering\small
\captionof{table}{Delivery success (\%) on the completed placement experiment. Each column uses the same 1,800 starts for all four conditions. The last row places robot 4 directly at its contact when space permits.}
\label{tab:scale}\smallskip
\begin{tabular}{lrr}\toprule
Team and entry & Original size & $1.5\times$ size \\ \midrule
Two robots & 55 & 29 \\
Three robots & 63 & 53 \\
Four, walk in & 56 & 46 \\
Four, place if clear & 57 & 46 \\ \bottomrule
\end{tabular}
\end{minipage}
\\

We found that drafting an additional robot cost 7.2 delivery points relative to staying at three on the original objects (95\% interval $-9.1$ to $-5.4$) and 6.6 points on the larger ones ($-8.4$ to $-4.8$). Placement was feasible for 242 of 1,057 joins at original size and 721 of 1,425 at the larger size. Even on the feasible joins at larger sizes, skipping the approach changed delivery by only $+0.8$ points.

\begin{figure}[!t]\centering
\includegraphics[width=\columnwidth]{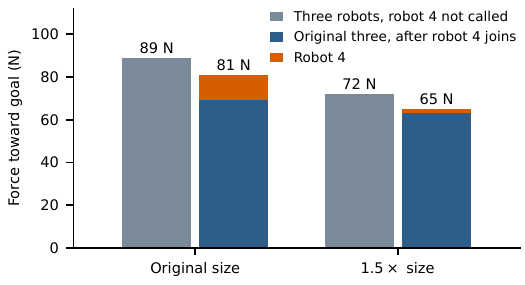}
\caption{Force toward the goal in matched continuations with and without robot 4. On original-size objects, the three incumbents supply 89\,N on their own but 69\,N once robot 4 joins, and robot 4 adds 12\,N. On objects enlarged $1.5\times$, the incumbents drop from 72 to 63\,N and robot 4 adds 2\,N.}\label{fig:force}\end{figure}

The force measurements showed that on original objects the first three robots supplied 89\,N along the goal direction when they continued alone and 69\,N after robot 4 joined (Fig.~\ref{fig:force}). The newcomer supplied 12\,N, which left a net decrease of around 8\,N in total useful force. On larger objects the first three went from 72 to 63\,N and robot 4 supplied only 2\,N. While the helper could reach its assigned contact, a group of four often resulted in a reduced team's push.

Four robots delivered where three failed on 4.9\% of original-size starts and 4.6\% of enlarged starts. The reverse occurred on 12.1\% and 11.1\%. We believe that this is a result of a combination of two main factors, shape and the learning of higher-level interactions. A reason we introduced a sphere and cylinder was to find if a robot could realize that pushing incredibly hard can make use of rolling with a robot that can act as a catcher. To see if this behavior would emerge, we rewarded quicker completion of tasks. We also tried using a curriculum where at first robots were randomized in positions around the object. This way the robots could learn either a leader-servant relationship or possibly find these implicit behaviors. While we did not find successful behaviors that we intended, we believe with more time and compute we could possibly reward shape and find ways to elicit these intended behaviors.

\subsection{How does coordination across different types of robots work?}
We spent a lot of time working on training a walker for both ANYmal and Spot from Boston Dynamics. Spot was a weaker robot overall and showed less success in the underlying walker policy and in the same MAPPO and IPPO setups and tasks. However, Spot brought an interesting extension of having an attached arm. We have seen multiple videos from RAI of how Spot has been able to find interesting behaviors in pushing tires and truly benefits from RL. We spent a portion of this project focusing on low weight objects with different centers of mass and shapes. Our goal was to find if IPPO and MAPPO could find interesting coordination that used the quadruped arm combo to interact with the object or even possibly with each other. An interesting finding we had was that Spot with an arm performed better in push tasks than without by swinging its arm to gain momentum and help push the object. Due to limited time we were not able to explore further down this area but it raises the question of how we could use different robots that have different behaviors to interact. An example of this would be an unstable object with a high center of mass and heavy weight. One could imagine a setup where a planner can infer latent information of the object and enlist the help of two Spot robots and two ANYmal robots. The ANYmal robots, which are heavier and have better walkers, could focus on the locomotion of the object while the Spot robots could focus on the control of the objects by using their arms to keep it standing. This experiment can be tested further with humanoids like the Unitree G1 forcing a planner to understand the strengths and weaknesses of different embodiments and smartly delegate work.

\subsection{Can smarter termination give better evaluations?}

Across two repeats, extending the deadline from 80 to 140\,s gained 9.5 delivery points [5.9, 12.9] for the original planner and 12.4 [9.2, 15.7] for the penalty planner. The penalty gained 0.1 points [$-2.9,3.2$] over the original at 80\,s and 3.0 [0.1, 6.0] at 140\,s. We set a max cap to the trajectory of 140 seconds due to timing limits on the Engaging Cluster but acknowledge the evaluations are not completely concrete. Especially on heavier weights, the robots are trending toward completing a task and with more time could improve as we saw from 80\,s to 140\,s, but could also get worse. An extension to this would be to train a validator that can reason through the robot execution and intent to determine whether to terminate or continue with an episode rather than our hard cutoff.

\section{Conclusion}
In this paper, we studied two ways to improve cooperative pushing. Firstly, we tested how changing where robots push on different objects affects task completion and general performance. We then followed this up by testing how performance changes as teams get larger and when teams are allowed to recruit help. Jointly trained IPPO and MAPPO pairs delivered the most objects overall, while explicit contact planning helped on shapes that required more specific contacts for coordination. On the 60\,kg arch, assigning contacts raised delivery success from 17.5\% with MAPPO to 72.5\% with the planner. Across the full twelve-shape benchmark, however, MAPPO delivered 61.4\% of objects and the planner delivered 55.6\%. The advantage of explicit coordination depended on the object but also gives a variety of routes to explore. We also changed limitations on timing cutoffs and found the planners were on the right path. On the ten-shape benchmark, giving each team another minute raised delivery by 9.5 points for the original planner and 12.4 points for the penalty planner. Both gained most on heavy objects but importantly the penalizing stalling contacts added a further 3.0 points over the original planner. For this we believe an extension creating a more concrete termination condition could improve performance and find that our policy works better than our reported values. 

The value of another robot also depended on how the team could use it. On the original-size objects, adding a third robot increased delivery success by 8.8 percentage points, while adding a fourth reduced it by 7.2 points. After the fourth robot joined, the first three robots produced 20\,N less force toward the goal, and the newcomer supplied only 12\,N, showing that the fourth robot hindered pushing ability. Even placing the fourth robot directly at an available contact did little to recover that loss. For the objects and controllers tested, three robots gave the best average result. This shows a simple weight-based decision is not sufficient for deciding when to find help. A planner deciding when to recruit should consider the object's shape, the space available for contact, and whether an additional robot can contribute force while its teammates sustain their push.

\section*{Disclosure of AI Use}
We used generative AI tools, primarily Claude (Anthropic), including Claude Opus 5.5, as a chat assistant and as a coding agent on our repository and compute cluster. Prompts were written by both humans and AI, and AI-assisted work was reviewed by both humans and AI before we relied on it. We take full responsibility for all content of this paper, including text, claims, code and figures produced with AI assistance.

\textit{Research design and analysis.} The research questions, hypotheses, task definition, contact game, recruitment framing and experimental design are our own, and the evaluation harnesses (matched starts, branching continuations and ablation arms) were built by hand. AI was not used to generate synthetic data, to develop theoretical models, to produce mathematical claims or proofs, or for translation. When MAPPO and IPPO performance stalled, we tested whether Claude Opus 5.5 could propose next steps for reward shaping on the underlying walker policy; the agent alternated between blaming the MAPPO rewards and the walker for three days, and none of its proposals were adopted. We also tried AI for qualitative review of long evaluation videos and found it unreliable, so all qualitative judgments of robot behavior in this paper are ours. Interpretations of the results are ours.

\textit{Implementation and data processing.} AI was used substantially to implement and debug the MuJoCo environment integration, cluster job setup, training scripts and code branches for the walker, pusher, MAPPO, IPPO and planner experiments. AI also wrote the scripts that aggregate evaluation logs into the tables and figures, produced evaluation videos, formatted the references and the \LaTeX{} layout, and suggested grammar and clarity edits to text we wrote.

\textit{Verification.} We reviewed all AI-written code before using it, checked the statistics we report against the per-episode evaluation logs in our repository, and regenerated AI-made figures from those logs. After the reward-shaping episode above, we limited AI agents to bounded tasks with explicit stopping criteria rather than open-ended iteration.

\FloatBarrier

\end{document}